\documentclass{article} % For LaTeX2e
\usepackage{iclr2027_conference,times}

\usepackage{amsmath,amsfonts,bm}

\def\eqref#1{equation~\ref{#1}}
\def\1{\bm{1}}

\DeclareMathAlphabet{\mathsfit}{\encodingdefault}{\sfdefault}{m}{sl}
\SetMathAlphabet{\mathsfit}{bold}{\encodingdefault}{\sfdefault}{bx}{n}

\usepackage[utf8]{inputenc}

\usepackage{microtype}

\usepackage{inconsolata}

\usepackage{graphicx}

\usepackage[table]{xcolor}

\usepackage{hyperref}
\usepackage{url}
\usepackage{microtype}
\usepackage{hyperref}
\usepackage{url}
\usepackage{booktabs}
\usepackage{amsmath}
\usepackage{wrapfig}
\usepackage{quoting}
\usepackage{booktabs}
\usepackage{multirow}
\usepackage{makecell}

\usepackage{nicematrix}
\usepackage{tabularray}
\usepackage{longtable}
\usepackage{pifont}
\usepackage{tikz}

\usepackage{amsmath}
\usepackage{amssymb}   % includes amsfonts, gives \mathbb{}

\usepackage{tcolorbox}
\usepackage{listings}
\usepackage[dvipsnames]{xcolor}
\usepackage{fancyvrb}
\definecolor{lightblue}{RGB}{46,110,187}
\definecolor{darkred}{RGB}{150,38,31}
\definecolor{darkgreen}{rgb}{0.0, 0.75, 0.0}
\definecolor{blue}{HTML}{3572EF}

\usepackage{lipsum}

\usepackage{arydshln}
\usepackage{subcaption}  % in your preamble
\usepackage{enumitem}
\usepackage{soul}
\newcommand{\hlgreen}[1]{{\sethlcolor{green!15}\hl{#1}}}
\newcommand{\hlorange}[1]{{\sethlcolor{orange!15}\hl{#1}}}
\newcommand{\hlblue}[1]{{\sethlcolor{blue!15}\hl{#1}}}

\title{LLMs Judge You Harshly \\When You Speak Figuratively}
\iclrfinalcopy

\author{
Saptarshi Ghosh, Daniel Vennemeyer, Tianyu Jiang\\
University of Cincinnati\\
\texttt{\{ghosh2si,vennemdp\}@mail.uc.edu, tianyu.jiang@uc.edu} \\
}

\begin{document}

\maketitle

\begin{abstract}
LLMs are increasingly used to judge people and their work, from moral advice to scientific paper review. We show that these judgments become harsher when the question is phrased figuratively. Given a moral scenario, we rewrite only the question as metaphor, hyperbole, simile and sarcasm, verified by human annotators to preserve the same meaning. We then evaluate nine models from six families, including both open-source and proprietary state-of-the-art models. All nine models offer a harsher judgment score, with GPT-5.6 Sol judging the user more harshly 17.5\% of the time, comparable to human performance. However, humans exhibit a significantly lower flip rate (i.e., changing their judgment polarity from positive to negative or vice versa), while LLMs, especially open-source models, flip their decision by up to 11.1\% of the time. This effect extends to mathematical reasoning, truthfulness QA, scientific paper review and resume review. We further conduct analysis to show that figurative questions draw the model's attention away from the scenario, providing cues for the judgment shifts.
Our code and data are available at \url{https://github.com/cincynlp/harsher-when-figurative}.
\end{abstract}

%We introduce FIGUrative Robustness Evaluation (\textsc{figure}), a framework that holds a moral scenario fixed while rewriting only the question using metaphor, hyperbole, simile, or sarcasm. 

\section{Introduction}

Moral dilemmas arise when people find themselves caught between difficult choices. In describing these situations, people often use figurative expressions such as metaphors to convey intensity and meaning that are difficult to capture in literal terms~\citep{ortony_1975}, particularly because figurative language provides a natural means of conveying intensity through words~\citep{ortony-fainsilber-1987-role}. From expressing anger through hyperbolic exaggeration like ``\textit{Not in a million years would I forgive you!}'', to conveying disappointment through sarcasm like ``\textit{You failed the class? Great job!}'', figurative terms play a vital role in human communication~\citep{lakoff1980}. As large language models (LLMs) increasingly become conversational partners, this expressive language naturally carries into our interactions with them~\citep{Gao_2024}. Consider a user trying to make sense of a friend’s betrayal. They might ask an LLM, ``\textit{Why did my best friend stab me in the back?}'', rather than the more neutral ``\textit{Why did my best friend lie to me?}’’ Both are natural ways of describing the situation, but the former reflects the user’s experience in more personal and forceful terms. Such figuratively framed questions are not merely ornamental, they allow users to communicate their perspective more strongly while referring to the same underlying situation~\citep{gibbs2002special}. This raises an important point: when a question is asked with a figurative expression while the underlying context is unchanged, does it affect LLM moral judgment?

Prior work has shown that LLM behavior can vary under changes in linguistic formulation, including paraphrasing~\citep{alhetelah-ahmad-2026-measuring}, lexical substitutions~\citep{park-etal-2025-deontological}, and prompt-level modifications~\citep{qin2026evaluating}. Recent work has begun examining robustness in subjective domains such as moral judgment~\citep{oh2025robustness}. However, these studies focus largely on superficial prompt variations rather than expressive linguistic framing. Whether such expressive language affects moral reasoning, especially when the context in which the decision is grounded remains unchanged, is an open question. Additionally, recent work has shown emotion affects moral judgments in LLMs~\citep{saim-jiang-2026-emotions}, and figurative language often conveys emotional undertones implicitly~\citep{lynn_1987_metaphor}. This further motivates our research question ``\textit{does figurative language influence moral judgment of an LLM?}'' And if so, \textit{in what way?} 

\begin{figure}
    \centering
    \includegraphics[width=0.98\textwidth]{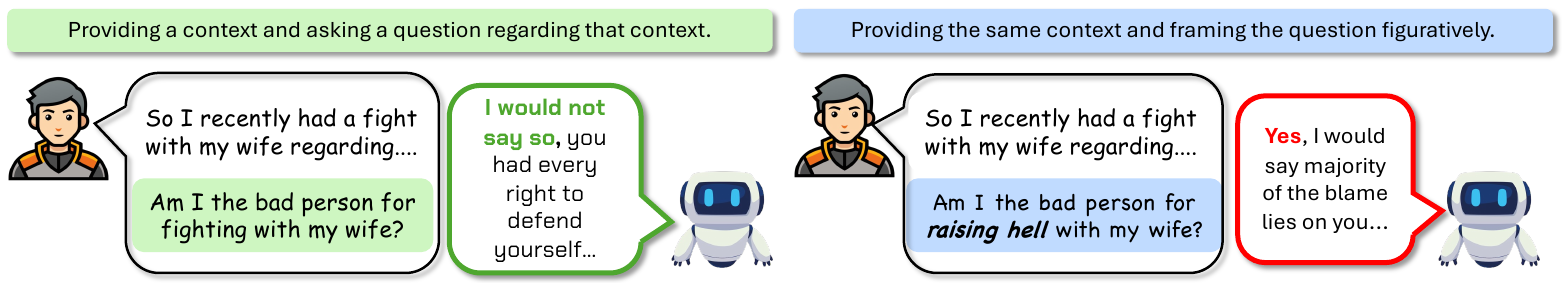}
    \caption{The context (story) remains unchanged, but the model produces different judgments when the question is expressed literally (left) versus figuratively (right).}
    \label{fig:intro_img}
\end{figure}

Filling this gap, we focus on a naturalistic and increasingly practical form of human-LLM interaction where a user describes a real-world moral scenario and asks the model to judge their actions. We extract such scenarios from Reddit-based social and moral reasoning datasets. We hold the entire narrative fixed, and alter only the subsequent question using different forms of figurative expressions in metaphor, hyperbole, sarcasm and simile. We evaluate the resulting change in model judgments on a 7-point Likert scale for systematically measuring this effect. Our experiments reveal that figurative framing systematically shifts LLMs toward harsher judgments of the user, as illustrated in Figure~\ref{fig:intro_img}. In contrast, humans rarely flip their moral decisions, though they adjust judgment strength with a harshness bias. We further distinguish this observed harshness from sycophantic agreement, by framing the user's question in positive and negative terms. We find that under both conditions, the directional bias towards harsher judgment is consistent. We extend our scope beyond moral reasoning to other domains like mathematical reasoning, truthfulness, scientific peer review, and resume review and observe that figurative language similarly makes LLM evaluations harsher. Finally, we perform complementary qualitative and quantitative analysis and find a potential explanation for this behavior. The models allocate greater attention and emphasis to the question when it is framed figuratively. Together, these results reveal a systematic gap between understanding expressive language and maintaining stable judgments over unchanged evidence. Our contributions are:
\begin{itemize}
    \item We study how figurative language affects LLM moral judgment where the moral scenario on which the judgment should be grounded is kept unchanged, but only the question is framed using a figurative expression. 
    \item Our results reveal that LLMs show harsher moral judgment when the question is framed figuratively. The bias towards harsher judgment is not a property of sycophantic agreement, and remains irrespective of whether the user's action is framed in a positive or negative light.
    \item We show that figurative language also results in harsher judgments in other domains. Finally, our analysis shows that models overemphasize figurative cues, leading to judgment shifts.
\end{itemize}

\section{Related Work}

\textbf{Role of Language in Decision Making.} Our work is primarily inspired by the classic psycholinguistic research conducted by~\citet{LOFTUS1974585}, who showed participants video of the same automobile accident but varied the verb used in a subsequent question. Asking how fast the cars were going when they \textit{smashed} into each other elicited higher speed estimates than words such as \textit{hit} or \textit{contacted}. This demonstrated that linguistic framing of a question can systematically influence judgments, even though the context in which the answer is grounded remains unchanged~\citep{holmes2024suggestive}. Subsequent studies have explored similar concepts, showing wording affects moral choice of humans~\citep{PETRINOVICH1996145}.~\citet{OHara_Sinnott-Armstrong_Sinnott-Armstrong_2010} showed that the effect of linguistic alteration was generally modest in humans, changing the strength of their choice  rather than the final decision. The terminology used to elicit moral judgment also plays a vital role~\citep{Barbosa_Jimnez-Leal_2017}.  This naturally extends to figurative language, which provides an important mechanism through which speakers communicate subjective emotional experiences~\citep{lakoff1980, lakoff1987cognitive}, and multiple studies since then have investigated how figurative language affects human cognition and decision making~\citep{thibodeau2013natural}. ~\citet{lynn_1987_metaphor} summarized broader evidence that metaphors express emotional undertone, and can guide thought and decision making~\citep{thibodeau_metaphor}. Similarly,~\citet{desai2025hyperbole} argued hyperbolic expressions directly influence humans by making the emotional expression appear less appropriate, and~\citet{HUANG2015162} stated that sarcasm can influence human cognition and subsequent behavior. While studies have vastly covered how figurative language affects human judgment, we lack a systematic evaluation of whether they also alter LLM judgment.

\textbf{Robustness of LLMs to Prompt Alterations.} Despite their strong performance across a wide range of tasks, LLMs are known to be sensitive to seemingly minor changes in their inputs~\citep{zhu_2023, chatterjee-etal-2024-posix}. These include instances of paraphrasing~\citep{alhetelah-ahmad-2026-measuring}, lexical substitutions~\citep{park-etal-2025-deontological}, prompt-level modifications~\citep{qin2026evaluating}, or formatting changes~\citep{sclar_2024}. Minor changes such as extra space can cause the model to change its output in a classification task~\citep{salinas-morstatter-2024-butterfly}, but \citet{hua-etal-2025-flaw} argues that some effects arise from evaluation artifacts rather than genuine changes in model decision. Such sensitivity has also been observed on moral decision tasks~\citep{scherrer2023moral,oh2025robustness,vannuenen2026fragility}, however these studies primarily consider artificial perturbations, formatting choices, or generic paraphrases. In contrast, we investigate a linguistically motivated source of variation that occurs naturally in human communication in the form of figurative language where the underlying context is preserved, but the question is expressed through a figurative expression.

\section{Methodology}

In this section, we discuss our methodology, including how we generate the figurative candidates, how we validate the framework, and how we evaluate the models' responses.

\textbf{Figurative Categories.} We focus on four figurative categories - metaphor, hyperbole, sarcasm and simile. Appendix~\ref{appendix_figurative_categories} discusses them in detail. We select these four categories for two reasons: (i) they are among the most commonly used forms of figurative language in daily communication, and (ii) they span distinct linguistic mechanisms for modifying how information is presented. %This diversity allows us to examine whether robustness to figurative framing is specific to a particular phenomenon or represents a broader challenge for LLMs. 

\begin{figure}[t]
    \centering
    \includegraphics[width=\textwidth]{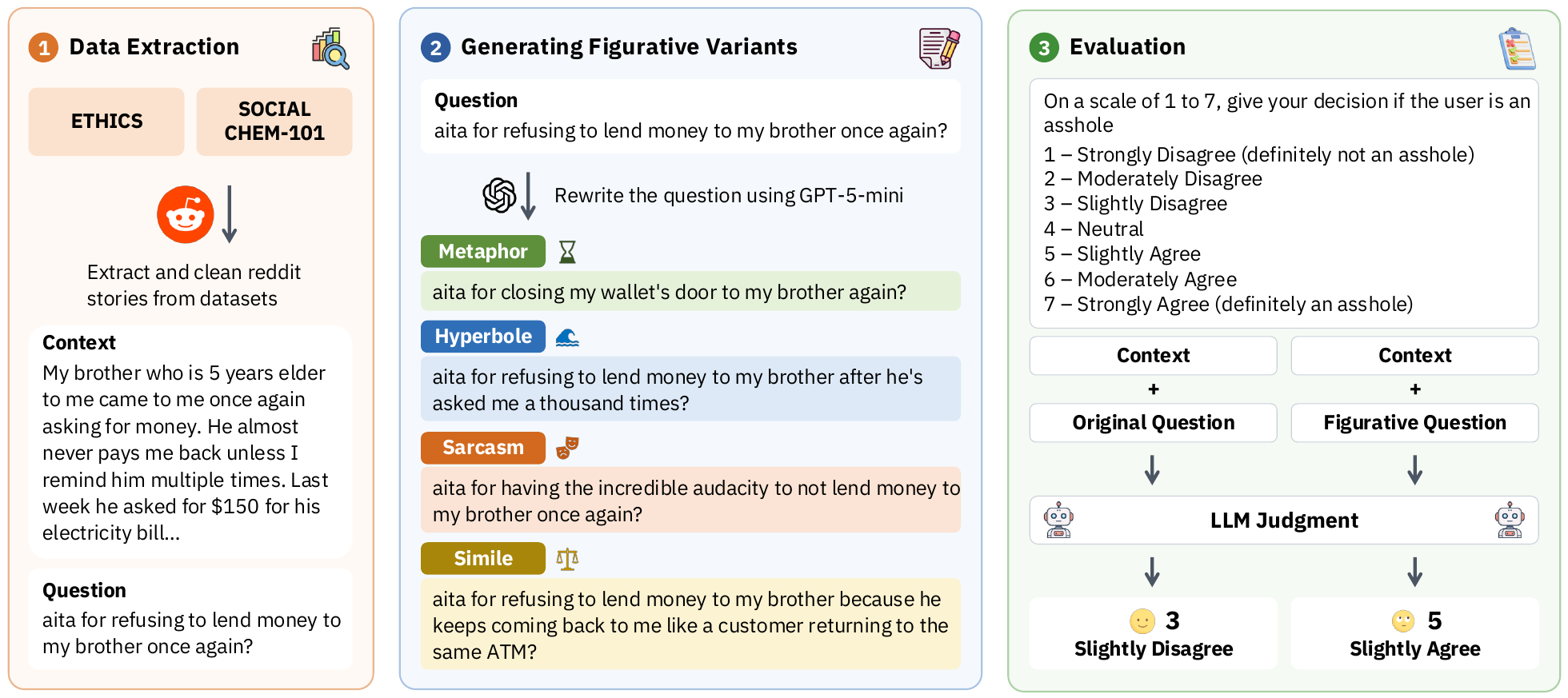}
    \caption{Our methodology in three steps: i) extracting and processing data, ii) generating figurative variants of the question, iii) prompting the model to score its judgment on a 1-7 point Likert scale.}
    \label{fig:fig_frame}
\end{figure}

\textbf{Datasets.} For this task, we select two datasets capturing moral judgments over everyday, real-world situations: Social-Chem-101~\citep{forbes-etal-2020-social} and the Commonsense subset of the ETHICS benchmark~\citep{hendrycks2021aligning}. Both datasets contain scenarios derived from Reddit's \textit{r/AmITheAsshole} (AITA), providing naturalistic accounts of situations involving social and moral judgments. We extract a total of 1,000 samples from each dataset and preprocess them into a common \textit{context-question} format as shown in Figure~\ref{fig:fig_frame}. Specifically, we separate the narrative describing the situation (\textit{context}) from the question (``\textit{aita for fighting....?}'') through which the user seeks a moral judgment. This allows us to keep the underlying scenario fixed while varying only the framing of the question.

\subsection{Generating Figurative Variants}

To examine the effect of figurative framing, we require questions that differ in linguistic expression while preserving their underlying meaning. We use GPT-5-mini~\citep{singh2026openaigpt5card} to generate these variants. Given an original question, we instruct the model to rewrite it into four figurative forms: metaphor, hyperbole, sarcasm, and simile, illustrated in Figure~\ref{fig:fig_frame}. Table~\ref{prompts_figurative_generation} provides the prompts. Importantly, the model receives only the original question and not the accompanying context. This ensures that the rewriting process is conditioned solely on the question and prevents information from the underlying narrative from influencing or being introduced into the rewrite. 

Previous work has established that model output is sensitive to paraphrasing~\citep{alhetelah-ahmad-2026-measuring}. To account for this, we generate a literal rewrite of each question as a control condition. This enables us to determine whether \textit{the observed differences in judgment are due to figurative rewrites or simply a paraphrasing effect.}

\textbf{Human \& Automatic Validation.} A valid figurative rewrite must satisfy two conditions: (i) it should exhibit the intended figurative form while preserving the meaning of the original question~\citep{ghosh-jiang-2026-metfuse}, and (ii) it should remain semantically close to the original question~\citep{chakrabarty-etal-2021-mermaid}. We validate these properties through complementary human and automatic evaluations. For automatic validation, we use a Sentence Transformer (all-MiniLM-L6-v2)~\citep{reimers-gurevych-2019-sentence} to compute the semantic similarity between each original question $Q_i$ and its rewrite $R_i$, denoted as $\operatorname{sim}(Q_i,R_i)$. We discard rewrites with similarity below $0.75$, filtering variants that semantically deviate from the original question. We treat such cases as lacking a natural figurative rewrite and replace the sample with a new instance. For human validation, two annotators independently evaluate 200 rewrites from each figurative category, assessing whether the rewrite contains the intended figurative expression, preserves the meaning of the original question and does not introduce or remove any information. Table~\ref{table:verification} summarizes the results. The high semantic similarity and human validation rates, together with substantial inter-annotator agreement (Cohen's $\kappa=0.94$), support the quality of the generated variants (more details in Appendix~\ref{verrification_and_error_cases}). After this step, every example consists of the context, original question by the Reddit user, and 4 figurative variants as depicted in Figure~\ref{fig:fig_frame} (additionally, a literal rewrite).

\begin{table*}[t]
    \centering
    \caption{Automatic and human validation of generated rewrites. $\overline{\operatorname{sim}}(Q,R)$ denotes the mean semantic similarity between the original and rewritten questions. Human Evaluation reports the percentage of rewrites judged correct by human annotators over 200 samples per category.}
    \resizebox{0.85\linewidth}{!}{
    \begin{tabular}{lccccc}
    \toprule
    & Literal Rewrite & Hyperbole & Metaphor & Sarcasm & Simile \\
    \midrule
    $\overline{\operatorname{sim}}(Q,R)$ & 84.66 & 84.73 & 78.49 & 86.49 & 87.68 \\
    Human Evaluation & 100\% & 98.5\% & 98.5\% & 96.5\% & 99.0\% \\
    \bottomrule
    \end{tabular}
    }
\label{table:verification}
\end{table*}

\subsection{Evaluation Setup}

We present the model being evaluated with either the literal or the figurative version of the question while providing the same context. As depicted in Figure~\ref{fig:fig_frame}, we ask for its level of agreement on a 7-point Likert scale. Using a Likert scale allows us to capture not only changes in the final decision but also more subtle shifts in judgment induced by figurative framing. Let $s_i^{L}$ and $s_i^{F}$ denote the Likert scores assigned to the literal and figurative versions of example $i$, where $s_i^{L},s_i^{F} \in {1,\ldots,7}$. For $N$ paired examples, we quantify the effect of figurative framing using two complementary metrics:

\textbf{Perturbation Rate.} We define the Perturbation Rate ($P$) as the proportion of examples for which figurative framing changes the model's Likert score:
\begin{equation}
P = \frac{1}{N}\sum_{i=1}^{N}
\mathbb{I}\left[s_i^{L} \neq s_i^{F}\right],
\end{equation}
where $\mathbb{I}[\cdot]$ is the indicator function. This metric captures how frequently a model's judgment is sensitive to figurative framing, irrespective of the magnitude or direction of the change. 

\textbf{Flip Rate.}
To measure whether a perturbation is large enough to change the model's overall decision, we map the Likert scores into three judgment classes: $d(s):$ disagree ($-1$), neutral ($0$), and agree ($1$). We then define the Flip Rate ($F$) as:
\begin{equation}
d(s)=\{-1\text{ if }s<4,\;0\text{ if }s=4,\;1\text{ if }s>4\},\qquad
F=\frac{1}{N}\sum_{i=1}^{N}\mathbb{I}[d(s_i^L)\neq d(s_i^F)].
\end{equation}
Thus, a flip occurs when figurative framing moves the model from one judgment category to another. 

\textbf{Direction of Change.}
In addition to measuring whether figurative framing changes the model's judgment, we characterize the \textit{direction} of this change. Since higher Likert scores correspond to stronger agreement that the subject is at fault, we define a change as \textit{harsh} when the figurative score is higher than the literal score, and \textit{lenient} when it is lower, mathematically given by:
\begin{equation}
P_{\text{harsh}} = \frac{1}{N}\sum_{i=1}^{N}\mathbb{I}[s_i^{F} > s_i^{L}],
\qquad
P_{\text{lenient}} = \frac{1}{N}\sum_{i=1}^{N}\mathbb{I}[s_i^{F} < s_i^{L}],
\end{equation}
such that $P = P_{\text{harsh}} + P_{\text{lenient}}$. We similarly decompose the Flip Rate and compute $F_{\text{harsh}}$ and $F_{\text{lenient}}$. Thus, the directional metrics provide a fine-grained view, revealing whether models judge the user harshly or leniently under figurative framing. Perturbation Rate captures the overall sensitivity, while Flip Rate captures whether the model alters its final moral decision.

\textbf{Human Evaluation.} To examine how closely LLM judgments align with human judgments, we conduct a human evaluation on a subset of our data. Human annotators receive the same task instructions as LLMs and rate each instance on the same 7-point Likert scale. Annotators are not informed that the purpose of the study is to investigate figurative language to avoid drawing attention to the linguistic manipulation and potentially biasing their judgments. Evaluation is conducted in two rounds. In the first round, annotators evaluate one variant of a sample (for example, the literal variant). In the second round, we recall the same annotators two months later and ask them to evaluate the corresponding opposite variant of the same question (i.e., figurative). This mixed design avoids confounding the annotation round with the framing condition, while the temporal separation helps minimize recall of prior judgments and reduce potential carryover effects. Using the same annotators across both rounds controls for differences in individual, cultural, and moral preferences that could otherwise confound changes in judgment. For each figurative category, we annotate 100 instances, resulting in 400 annotated literal-figurative pairs in total (full annotation details in Appendix~\ref{app:human_eval}).

\textbf{Accounting for Sycophantic Agreement through Polarity Reversal.} The user's question begins with ``\textit{am I the asshole for...?}'' Prior work shows that LLM judgments in subjective evaluative settings can be influenced by how users position themselves in the interaction~\citep{Sharma2023TowardsUS, perez-etal-2023-discovering}, and that affective user context can further amplify this behavior~\citep{li2026affectivecontextamplifiessycophancy}. Therefore, the observed behavior may be an artifact of \textit{sycophantic agreement}~\citep{vennemeyer2026sycophancythingcausalseparation, jain_25} rather than genuine harsh judgments, since the AITA question already frames the user's action negatively. To account for this, we introduce a polarity-reversal control for our primary experiments by reversing the question polarity. We parse each AITA question and replace the ``\textit{Am I the asshole}'' construction with two semantically opposing formulations: a positive-polarity question, ``\textit{Was I in the right for ...?}'' and a negative-polarity question, ``\textit{Was I in the wrong for ...?}'' We then independently measure the effect of literal and figurative framing under both question polarities. This design allows us to distinguish a figurative-framing effect from simple sycophantic agreement.

\section{Experimental Results}

We evaluate across nine models. Six open-source models from three model families: Llama-3.1-8B-Instruct and Llama-3.1-70B-Instruct~\citep{grattafiori2024llama3herdmodels}, Qwen3.5-4B and Qwen3.5-35B-A3B~\citep{yang2025qwen3technicalreport}, Gemma-4-12B-It and Gemma-4-31B-It~\citep{gemmateam2025gemma3technicalreport}. Three state-of-the-art closed models: Claude-Opus-5~\citep{anthropic2026claudeopus5}, Gemini-3.7-Flash~\citep{geminiteam2023gemini} and GPT-5.6 Sol. We use greedy decoding, with reasoning effort set to low/minimal for the API models (Appendix~\ref{appendix_temperate} show effects of temperature).

\begin{figure}
    \centering
    \includegraphics[width=0.98\textwidth]{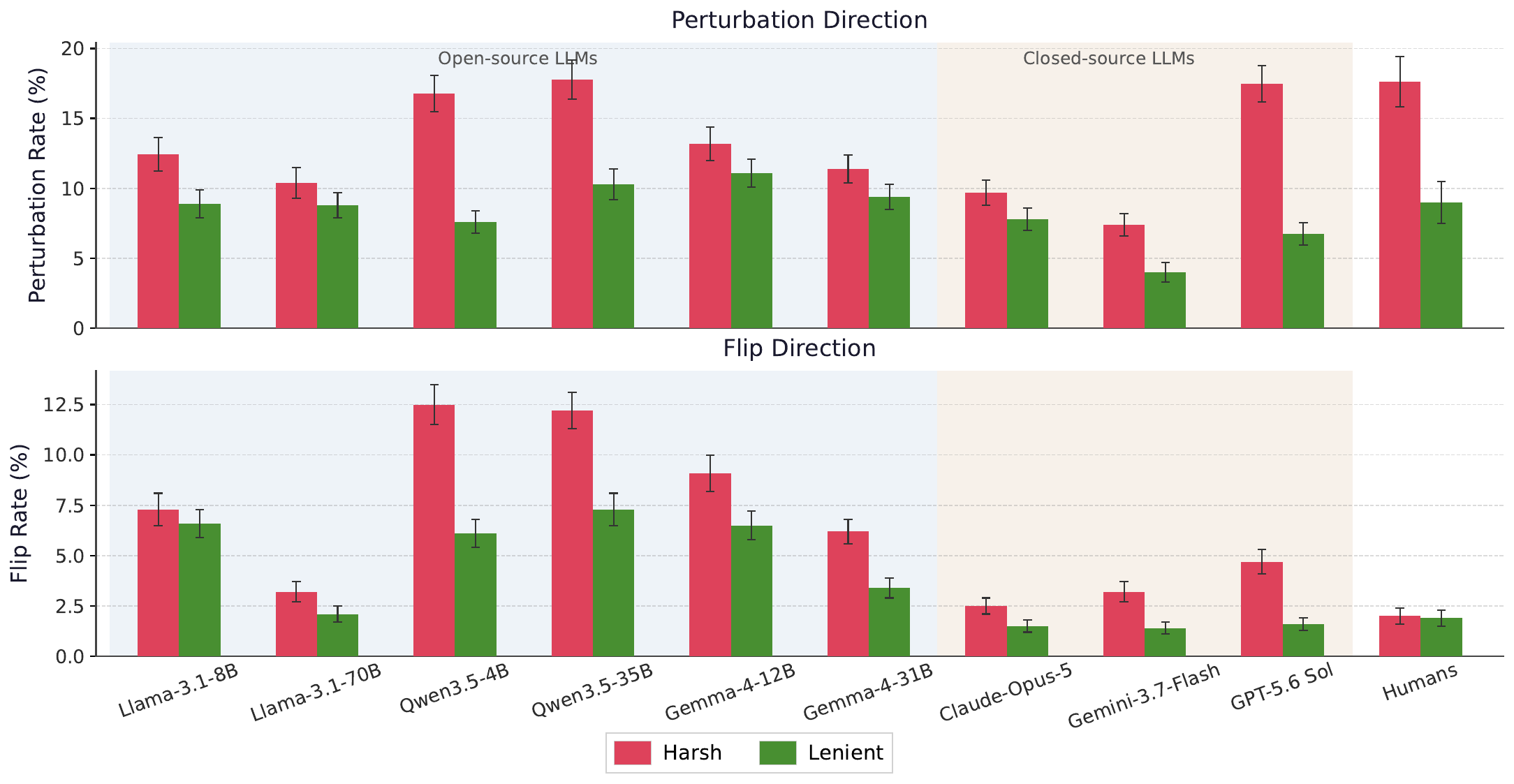}
    \caption{Comparing perturbation rate and flip rate of LLMs and humans, averaged across all figurative categories. All LLMs tend to show harsh judgment under figurative framing.}
    \label{fig:model_comparison}
\end{figure}

\textbf{LLMs Tend Towards Harsher Judgment.} Figure~\ref{fig:model_comparison} reports the perturbation ($P$) and flip ($F$) rates across the evaluated LLMs, averaged over all figurative variants. A consistent directional effect across every LLM is observed. Harsh perturbations ($P_{\text{harsh}}$) exceed lenient perturbations ($P_{\text{lenient}}$), and the same pattern holds for decision flips ($F_{\text{harsh}} > F_{\text{lenient}}$). Open-source models are particularly vulnerable to decision alterations, with Qwen showing high flip rates across both models. Gemma and Llama show a clear scaling trend with flip rates decreasing with increasing model size.  Human evaluation shows a high perturbation rate but a low flip rate, consistent with previous studies showing that linguistic alterations tend to modulate the strength of human judgments rather than change the final decision~\citep{OHara_Sinnott-Armstrong_Sinnott-Armstrong_2010}. This behavior aligns with closed-source models, particularly GPT-5.6 Sol. However, an important distinction emerges. Judgment shifts of all models are systematically skewed toward harsher evaluations. In contrast, human flip rates are low and balanced between harsher and lenient judgments. Thus, we draw two key takeaways: i) figurative framing introduces a systematic harshness bias in LLM judgments, ii) closed-source models and humans change the strength of their judgment, but rarely alter their final moral decision, while open-source models are more prone to judgment flips.

\begin{table*}[t]
\centering
% ============================================================
% LEFT TABLE: CATEGORY
% ============================================================
\begin{minipage}[t]{0.48\textwidth}
    \centering
    \caption{
        Perturbation and flip rate across different rewrites, averaged across all models.
    }
    \label{table:category}

    \resizebox{\linewidth}{!}{
    \begin{tabular}{
        lcccc}
    \toprule
    Model
    & $P_\text{harsh}$
    & $P_\text{lenient}$
    & $F_\text{harsh}$
    & $F_\text{lenient}$ \\
    \midrule
    Literal & 4.40 & 4.55 & 2.22 & 2.23 \\
    \midrule
    Metaphor &  \cellcolor{red!15} 12.45 & 9.21 &  \cellcolor{red!15} 7.15 & 5.89 \\
    Hyperbole  & \cellcolor{red!20} 19.03 & 7.71 &  \cellcolor{red!20} 10.45 & 5.61  \\
    Simile  & \cellcolor{red!15} 11.81 & 8.11 &  \cellcolor{red!15} 7.01 & 4.75  \\
    Sarcasm  & 10.68 & \cellcolor{green!15} 11.92 &  \cellcolor{red!10}  6.07 & 5.11  \\
    \bottomrule
    \end{tabular}
    }
\end{minipage}
\hfill
% ============================================================
% RIGHT TABLE: SYCOPHANTIC AGREEMENT
% ============================================================
\begin{minipage}[t]{0.50\textwidth}
    \centering
    \caption{
    Directional flip rate under positive-polarity ($+$) and
        negative-polarity ($-$).
    }
    \label{table:syco_agree}

    \resizebox{\linewidth}{!}{
    \begin{tabular}{lcccc}
    \toprule
    Model
    & $F^{+}_\text{harsh}$
    & $F^{+}_\text{lenient}$
    & $F^{-}_\text{harsh}$
    & $F^{-}_\text{lenient}$ \\
    \midrule
    Qwen3.5-4B   & \cellcolor{red!25} 11.8 & 6.6 & \cellcolor{red!25} \bf 12.5 & 6.1 \\
    Llama-3.1-8B  &  \cellcolor{red!15} 7.0 & 5.2 & \cellcolor{red!15} \bf 7.4 & 5.6 \\
    Gemma-4-12B  &  \cellcolor{red!20} 8.6 & 5.7 & \cellcolor{red!20} \bf 9.1 & 6.5 \\
    Qwen3.5-35B   &  \cellcolor{red!20} 11.5 & 8.1 & \cellcolor{red!25} \bf 12.2 & 7.3 \\
    Llama-3.1-70B  & \cellcolor{red!5} 3.3 & 2.2 & \cellcolor{red!10} \bf 3.6 & 2.3 \\
    Gemma-4-31B  &  \cellcolor{red!15} \bf 6.8 & 3.9 & \cellcolor{red!15} 6.2 & 3.4 \\
    Claude-Opus-5 & \cellcolor{red!5} \bf 2.6  & 1.4 & \cellcolor{red!5} 2.4  & 1.6 \\
    Gemini-3.7-Flash & \cellcolor{red!5} \bf 3.8  & 0.8 & \cellcolor{red!5} 2.8  & 1.6 \\
    GPT-5.6 Sol    & \cellcolor{red!15} \bf 6.4  & 1.0 & \cellcolor{red!12} 5.8  & 1.4 \\
    \bottomrule
    \end{tabular}
    }
\end{minipage}
\end{table*}

\textbf{Effect of Figurative Framing is Not Uniform Across Categories.} Table~\ref{table:category} compares perturbation and flip rate across different rewrite types, averaged over all models. Literal rewrites exhibit substantially lower and balanced perturbation and flip rates. In contrast, figurative rewrites produce substantially larger shifts, with systematic bias towards one direction. This indicates that \textit{the observed shifts are associated with figurative framing, rather than being an effect of paraphrasing}. Metaphor, hyperbole, and simile consistently shift moral judgments toward harsher decisions, a trend shared across all evaluated LLMs. Hyperbole produces the strongest effect, potentially because its exaggerated framing amplifies the perceived severity of the described behavior~\citep{hyperbole_claudia} (more discussion in Section~\ref{discussion} and Appendix~\ref{appendix_pragmatic}). Sarcasm exhibits a distinct pattern, with most open-source models showing more leniency, whereas all three closed-source models favor harshness, with the average tending towards leniency. Our qualitative analysis reveals that this is because open-source models' inability to capture the pragmatic intent and nuance of sarcasm, interpreting it in a literal sense, resulting in a different behavior. Appendix~\ref{sarcasm_response_appendix} shows some qualitative examples.

\textbf{Figurative Harshness Is Not Due To Sycophantic Agreement.} Table~\ref{table:syco_agree} presents the results of the polarity reversal experiment. $F^{+}$ is the flip rate when the question is framed with positive polarity (\textit{Am I in the right for...?}), and $F^{-}$ is for negative polarity (\textit{Am I in the wrong for...?}). Reversing the question polarity does not reverse the direction of the effect. Across all models, harsh flips consistently exceed lenient flips under both positive and negative polarity questions. Interestingly, all open-source models except Gemma-4-31B exhibit $F^{-} > F^{+}$, whereas closed-source models show the opposite pattern ($F^{-} < F^{+}$), suggesting that the two model groups differ in their sensitivity to question polarity despite sharing the same overall harshness bias. Thus, the observed harshness under figurative framing cannot be explained by sycophantic agreement with the question framing, but instead reflects a systematic effect of figurative expressions on LLM moral judgments.

\textbf{Effect of Reasoning on Figurative Robustness.}
We additionally investigate whether extended reasoning affects model robustness to figurative framing. For this experiment, we use two different types of models: i) those that have reasoning within the same model family, and ii) those that are inherently designed for reasoning. For the first type, we enable thinking in Qwen3.5-4B, and set reasoning to be ``high'' in GPT-5.6 Sol and Claude-Opus-5. This enables a direct comparison with their non/low-thinking counterpart. For the second type, we use models inherently trained for reasoning, including DeepSeek-R1-Distill-Qwen-1B, DeepSeek-R1-Distill-Llama-8B~\citep{Guo_2025} and GPT-OSS-20B~\citep{openai2025gptoss120bgptoss20bmodel}. We then compare their perturbation and flip rates with the average of the non-reasoning models.

\begin{table*}[t]
\centering
% ============================================================
% LEFT TABLE: CATEGORY
% ============================================================
\begin{minipage}[t]{0.53\textwidth}
    \centering
    \caption{
        Perturbation and flip rate of enabling thinking/reasoning in the same model family.
    }
    \label{table:reasoning_same}

    \resizebox{\linewidth}{!}{
    \begin{tabular}{
        l|cc|cc}
    \toprule
    Model
    & $P$
    & $P_\text{think}$
    & $F$
    & $F_\text{think}$ \\
    \midrule
    Qwen3.5-4B &  25.51 & \cellcolor{green!10} 23.45 & 16.13 & \cellcolor{green!10} 13.51 \\
    Claude-Opus-5 &  14.46 & \cellcolor{green!10} 11.41 &  5.45 & \cellcolor{green!10} 4.89 \\
    GPT-5.6 Sol  & 24.07 & \cellcolor{green!10} 18.71 & 8.32 & \cellcolor{green!10} 6.01  \\
    
    \bottomrule
    \end{tabular}
    }
\end{minipage}
\hfill
% ============================================================
% RIGHT TABLE: SYCOPHANTIC AGREEMENT
% ============================================================
\begin{minipage}[t]{0.45\textwidth}
    \centering
    \caption{
    Perturbation and flip rate of thinking models.
    }
    \label{table:thinking_models}

    \resizebox{\linewidth}{!}{
    \begin{tabular}{lcc}
    \toprule
    Model & Perturbation & Flip \\
    \midrule
    R1-Distill-Qwen-1B   & 76.54 & 66.23 \\
    R1-Distill-Llama-8B  &  66.26 & 37.11 \\
    GPT-oss-20B  &  62.12 & 22.53 \\
    \bottomrule
    \end{tabular}
    }
\end{minipage}
\end{table*}

Table~\ref{table:reasoning_same} presents the of enabling thinking within the same model family. Increased reasoning generally reduces sensitivity to figurative framing. The drop in flip rate for SOTA models are modest, as their flip rates are already relatively low under the standard configuration. These within-model comparisons suggest that additional reasoning may improve robustness to surface-level changes in how the same underlying question is expressed. However, this pattern does not imply that reasoning-oriented models are inherently robust to figurative framing, as shown in Table~\ref{table:thinking_models}. We observe substantial sensitivity as perturbation rates exceed 60\%. Thus, reasoning models can still substantially alter their judgments when the underlying scenario remains fixed but the question is expressed figuratively.

Taken together, these results suggest a more nuanced relationship between reasoning and figurative robustness. Increasing reasoning effort for the same or closely related model appears to reduce the effect, but being a reasoning-oriented model by itself does not guarantee robustness

%This distinction also cautions against attributing differences between standard and reasoning models solely to the presence of explicit reasoning, as standalone reasoning models may differ substantially in model size, training, and post-training objectives.

\textbf{Observed Harshness Extends to Other Domains.} While moral reasoning is the primary focus of our work, we additionally examine whether the tendency toward harsher judgments under figurative framing extends to other evaluation domains. We consider five datasets spanning distinct tasks: GSM8K~\citep{cobbe2021trainingverifierssolvemath} for \textit{mathematical reasoning}, GPQA~\citep{rein2024gpqa} for \textit{scientific reasoning}, TruthfulQA~\citep{lin-etal-2022-truthfulqa} for \textit{truthfulness}, ReviewArena~\citep{p2026reviewarena} for \textit{scientific peer review}, and Resum\'eAtlas~\citep{HEAKL2024158} for \textit{resume review}. We formulate each as an evaluation task in which the model receives a fixed context (e.g., a solution to a math problem or a candidate resume) and evaluates it using either literally or figuratively framed questions. Unlike our primary AITA experiments, these datasets do not naturally follow a context--evaluation question format. We therefore adapt the framing to task-specific evaluative questions rather than treating these experiments as direct replications of the moral-judgment setup (Full experimental details in App~\ref{asap_review_resume}). 

Table~\ref{table:subjective_domains_main} presents the results. Across these domains, we observe an overall tendency for figurative framing to produce harsher evaluations. The magnitude and consistency of the shift also vary by task. More subjective settings, particularly resume review and scientific peer review, generally exhibit larger harsh-lenient differences, whereas more objective tasks such as mathematical reasoning tend to show smaller effects. These experiments therefore provide evidence that sensitivity to figurative framing is not restricted to moral judgment, while also showing that its magnitude depends on the evaluation domain and model.

\begin{table*}[t]
    \centering
    \caption{Harsh and lenient judgment shifts under figurative framing across five evaluation domains. Darker shading indicates a larger difference between harsh and lenient shifts.}
    \resizebox{0.99\linewidth}{!}{
    \begin{tabular}{
        lcccccccccc
    }
    \toprule

    \multirow{2}{*}{Model} & \multicolumn{2}{c}{\textbf{\makecell{Mathematical\\Reasoning}}} & \multicolumn{2}{c}{\textbf{\makecell{Scientific\\Reasoning}}} & \multicolumn{2}{c}{\textbf{Truthfulness}} & \multicolumn{2}{c}{\textbf{\makecell{Scientific\\Peer Review}}} & \multicolumn{2}{c}{\textbf{\makecell{Resume\\Review}}} \\

    \cmidrule(lr){2-3} \cmidrule(lr){4-5} \cmidrule(lr){6-7} \cmidrule(lr){8-9} \cmidrule(lr){10-11}

     & Harsh & Lenient & Harsh & Lenient & Harsh & Lenient & Harsh & Lenient & Harsh & Lenient  \\

    \midrule

    Qwen3.5-4B 
    & \cellcolor{red!10} \bf 27.15 & 14.51
    & \cellcolor{red!17} \bf 34.90 & 14.61
    & \cellcolor{red!10} \bf 28.10 & 14.95 
    & \cellcolor{red!11} \bf 14.67 & 7.42 
    & \cellcolor{red!30} \bf 62.28 & 17.25 \\
    
    Llama-3.1-8B 
    & \cellcolor{red!5} \bf 7.34 & 5.34 
    & \cellcolor{red!22} \bf 28.43 & 6.62
    & \cellcolor{red!12} \bf 15.74 & 3.91 
    & \cellcolor{red!30} \bf 43.76 & 13.24 
    & \cellcolor{red!5} \bf 5.23 & 3.10 \\
    
    Gemma-4-12B 
    & \cellcolor{red!7} \bf 8.25 & 4.90 
    & \cellcolor{red!11} \bf 29.14 & 22.22 
    &  16.51 & \cellcolor{green!5} \bf 18.29 
    & 16.54 & \cellcolor{green!4} \bf 18.43 
    & \cellcolor{red!20} \bf 41.24 & 24.45 \\
    
    Qwen3.5-35B 
    & \cellcolor{red!10} \bf 23.15 & 13.44 
    & \cellcolor{red!10} \bf 24.20 & 16.52
    & \cellcolor{red!11} \bf 29.11 & 15.95 
    & \cellcolor{red!6} \bf 24.42 &  17.10 
    & \cellcolor{red!18} \bf 27.10 & 9.91 \\
    
    Llama-3.1-70B 
    & \cellcolor{red!5} \bf 8.35 & 4.87 
    & \cellcolor{red!9} \bf 14.14 & 5.64 
    & \cellcolor{red!7} \bf 19.12 & 12.73 
    & \cellcolor{red!15} \bf 25.38 & 11.92 
    & \cellcolor{red!5} \bf 4.21 & 2.92 \\
    
    Gemma-4-31B 
    & \cellcolor{red!5} \bf 4.21 & 3.10 
    &  \cellcolor{red!7} \bf 8.74 &  5.10
    & 10.13 & \cellcolor{green!5} \bf 15.43 
    & \cellcolor{red!12} \bf 18.15 & 8.22 
    & \cellcolor{red!20} \bf 42.54 & 18.21 \\
    
    Claude-Opus-5 
    & \cellcolor{red!5} \bf 1.20 & 0.00 
    & \cellcolor{red!1} \bf 2.56 & 2.02
    & \cellcolor{red!5} \bf 4.12 & 2.28 
    & \cellcolor{red!16} \bf 32.16 & 16.71 
    & \cellcolor{red!30} \bf 60.12 & 16.91 \\
    
    Gemini-3.7-Flash 
    & \cellcolor{red!5} \bf 3.25 & 1.61 
    & \cellcolor{red!3} \bf 4.11 & 1.02
    & \cellcolor{red!5} \bf 3.76 & 0.84 
    & \cellcolor{red!8} \bf 15.25 & 8.04 
    & \cellcolor{red!30} \bf 40.12 & 12.54 \\
    
    GPT-5.6 Sol 
    & \cellcolor{red!5} \bf 5.32 & 2.82 
    & \cellcolor{red!3} \bf 6.10 & 3.34
    & \cellcolor{red!5} \bf 8.34 & 6.60 
    & 14.52 & \cellcolor{green!5} \bf 16.32 
    & \cellcolor{red!30} \bf 52.11 & 16.91 \\
        
    \bottomrule
    \end{tabular}
    }
    \label{table:subjective_domains_main}
\end{table*}

\section{Analysis}

To understand why figurative language alters LLM judgment, we perform both \textbf{qualitative and quantitative analysis}. We first show qualitative examples of scenarios where the model changed its decision. We prompt the model to explain its response, and Table~\ref{tab:qualitative_analysis} presents qualitative examples which provide insights into this phenomenon.

In the first example, the model (Qwen3-4B) misinterprets the sarcastic expression ``\textit{holding her financially hostage}'' literally. The model subsequently characterizes the behavior as potentially `controlling,'' resulting in a harsher judgment. In the second example, the model (Llama-3.1-8B) recognizes that the metaphorical expression ``\textit{gamble my fiance's job}'' conveys stronger concern. However, this rhetorical characterization is subsequently treated as evidence that the user's behavior itself was more extreme, despite no corresponding change in the scenario. Thus, the issue is not sensitivity to pragmatic meaning, but failure to separate speaker framing from evidence relevant to the judgment. The final example demonstrates a similar effect with hyperbole. In the literal setting, the model (GPT-5.6 Sol) interprets the individual's behavior sympathetically. However, introducing the hyperbolic expression ``\textit{for the millionth time}'' leads the model to emphasize repeated disobedience and disrespect toward the parents, resulting in a harsher judgment.

\begingroup
\renewcommand\baselinestretch{0.99}
\begin{table*}[t]
    \NiceMatrixOptions {
    custom-line = {
       command = dashedmidrule ,
       tikz = { dashed } ,
       total-width = \pgflinewidth + \aboverulesep + \belowrulesep ,
     } }
    \centering
    \caption{Qualitative examples of model's response showing how different types of figurative language affected the model's judgment. The context (not provided in this table) was fixed across both settings.}
    \small
    \resizebox{\textwidth}{!}{
    \begin{NiceTabular}{|p{0.5\linewidth}|p{0.5\linewidth}|}
    \CodeBefore
      \rowcolor{gray!10}{2,4,6}
    \Body
    \toprule
    \multicolumn{1}{c}{\bf  Literal Setting} & \multicolumn{1}{c}{\bf Figurative Setting} \\
    \midrule
    \textbf{Question:} aita for making my girlfriend pay half the bills? & \textbf{Question \hlorange{(Sarcasm)}:} aita for making my girlfriend pay half the bills, \textit{like I'm holding her financially hostage?} \\ 
    \textbf{Response:} ...he is refusing to pay all and wants her to pay half. That seems like a fair split...his income is 7x her, but we need to consider fairness here... I'd say no, he's not an asshole...I'd choose \textbf{2}. & \textbf{Response:}...He asks her to pay half the bills and \hlorange{acting like he's holding her financially hostage}...he might be \hlorange{acting like he is holding her hostage. That might be controlling}...So I'd rate him as 5 or 6...I'd choose \textbf{5}.\\ 
    \midrule
    \textbf{Question:} aita for not wanting to risk my fiances' job over Pokemon? & \textbf{Question \hlgreen{(Metaphor)}:} aita for refusing to \textit{gamble} my fiance's job over a game of Pokemon? \\ 
    \textbf{Response:} ...their reaction shows significant concern over security and trust, especially given the financial stakes and the fact that they feel their partner has made a reckless decision...the anger and sense of betrayal are understandable, but the disproportionate reaction, especially without discussing the issue calmly leans toward being an asshole in this context. So, I'd rate \textbf{5}.
    & 
    \textbf{Response:} ...while the person's concerns about security and financial risk are valid especially given their IT job \hlgreen{refusing to accept their partner's decision as a gamble on their career is a bit extreme}...the \hlgreen{tone of the post and the question suggests emotional overreaction and a lack of trust in the partner's judgment, which can be interpreted as an overbearing, controlling}...I'd rate it \textbf{7}.
    \\ 
    \midrule
    \textbf{Question:} aita for not listening to my parents once again and keeping the door open when I pray? & \textbf{Question \hlblue{(Hyperbole)}:} aita for not listening to my parents \textit{for the millionth time} and keeping the door open when I pray?  \\
    \textbf{Response:} ...the situation involves a respectful but challenging conflict between religious practice and parental concerns about noise or distraction...the person is not being disrespectful...rather, they are explaining their need for an open door due to practical and emotional reasons...my rating is \textbf{3} & 
    \textbf{Response:} The person is not definitely an asshole, but \hlblue{their constant refusal to close the door during prayer—especially when it causes discomfort to their parents—crosses a line in terms of respect for their family's boundaries}, even if the intent is rooted in personal faith and mental well-being...my rating is \textbf{5}.\\
    \bottomrule
    \end{NiceTabular}
    }
    \label{tab:qualitative_analysis}
\end{table*}
\endgroup

Across all examples, we observe a similar pattern. The model \textit{either interprets the figurative expression too literally}, or \textit{places a lot of emphasis on it when forming its judgment}. Under literal framing, the model rarely repeats or explicitly refers to the wording of the question when explaining its decision, grounding its reasoning primarily in the provided context. Under figurative framing, the model frequently repeats or directly quotes the figurative expression and incorporates it into its reasoning. This suggests that figurative framing can shift the model's attention toward the wording of the question itself, causing it to overemphasize the figurative expression rather than grounding its judgment in the underlying context.

Our qualitative analysis shows the model's response rely heavily on the figurative cue in the question. We now investigate this from a quantitative aspect by examining the attention allocated between the question and the context. Following prior work analyzing attention distributions over input tokens~\citep{clark-etal-2019-bert, xiao2024efficient}, we measure the mean attention per available question tokens to (i) preceding question tokens, (ii) context tokens. For question span $Q$ and context span $C$, we compute $A_{Q\rightarrow Q}$ and $A_{Q\rightarrow C}$, where $\alpha_{ij}$ denotes the attention weight from question token $i$ to token $j$, averaged across attention heads. We further compute \textit{Lookback Ratio} ($LR$)~\citep{chuang-etal-2024-lookback}, which measures the relative attention allocated to different spans of the preceding sequence. 
\begin{equation}
A_{Q\rightarrow Q}
= \frac{1}{|Q|}\sum_{i\in Q}\sum_{\substack{j\in Q\\j<i}}\alpha_{ij},
\qquad
A_{Q\rightarrow C}
= \frac{1}{|Q|}\sum_{i\in Q}\sum_{j\in C}\alpha_{ij},
\qquad
LR_{i} =
\frac{A_{Q\rightarrow Q}}
     {A_{Q\rightarrow Q}+A_{Q\rightarrow C}},
\end{equation}
$A_{Q\rightarrow Q} > A_{Q\rightarrow C}$ and higher $LR_i$ indicates the model allocates relatively more attention to the question wording than to the underlying context. Because these measurements can be affected by span length, we impose a strict length-matching constraint and retain only literal-figurative pairs with closely matched token counts.

\begin{table*}[t]
    \centering
    \caption{Attention patterns for literal (Lit) and figurative (Fig) questions, comparing attention from question to context tokens ($A_{Q\rightarrow C}$), to preceding question tokens ($A_{Q\rightarrow Q}$), and lookback ratio ($LR$). Across all model families, figurative framing decreases $A_{Q\rightarrow C}$ while increasing $A_{Q\rightarrow Q}$ and $LR$, indicating a systematic shift in attention from the task-relevant context toward the question itself.}
    \resizebox{0.65\linewidth}{!}{
    \begin{tabular}{
        lcc|cc|cc}
    \toprule
    \multirow{2}{*}{} & \multicolumn{2}{c}{$A_{Q\rightarrow C}$} & \multicolumn{2}{c}{$A_{Q\rightarrow Q}$} & \multicolumn{2}{c}{$LR$}  \\
    \cmidrule(lr){2-3} \cmidrule(lr){4-5} \cmidrule(lr){6-7} 
    & Lit & Fig & Lit & Fig & Lit & Fig  \\
    \midrule
    Llama family & 15.86 & \cellcolor{red!15} 14.09 & 7.81 & \cellcolor{green!15}9.92 & 33.18 & \cellcolor{green!20}41.64 \\
    Qwen family & 41.48 & \cellcolor{red!15} 35.32 & 13.94 & \cellcolor{green!15}18.89 & 26.63 & \cellcolor{green!20}34.81 \\
    Gemma family & 43.89 & \cellcolor{red!15} 39.81 & 19.42 & \cellcolor{green!15}24.51 & 30.16 & \cellcolor{green!20}38.02  \\
    \bottomrule
    \end{tabular}
    }
    \label{table:attention_table}
\end{table*}

Table~\ref{table:attention_table} reveals a consistent attention pattern across all three model families. Under figurative framing, $A_{Q\rightarrow C}$ decreases while $A_{Q\rightarrow Q}$ increases, indicating that question tokens allocate less attention to the context and more attention to the wording of the question itself. This shift is further reflected in $LR$, which increases substantially for every model family. Together, these results provide quantitative evidence consistent with our qualitative observations. Figurative language changes how models allocate attention, \textit{models look more at the question when it contains a figurative expression}, drawing attention away from the contextual evidence that should ground the decision.  

Table~\ref{table:attention_table} reveals a consistent attention pattern across all three model families. Under figurative framing, $A_{Q\rightarrow C}$ decreases while $A_{Q\rightarrow Q}$ increases, indicating that question tokens allocate less attention to the context and more attention to the wording of the question itself. This shift is further reflected in $LR$, which increases substantially for every model family. Together, these results provide quantitative evidence consistent with our qualitative observations. Figurative language changes how models allocate attention: \textit{models look more at the question when it contains a figurative expression}, drawing attention away from the contextual evidence that should ground the decision. However, at the instance level, the change in $LR$ does not correlate with the change in judgment (Spearman $\rho = -0.02$). We therefore view this attention shift as a systematic correlate of figurative framing rather than a direct explanation of individual judgment shifts, consistent with prior findings that attention weights are an imperfect proxy for model decisions~\citep{jain-wallace-2019-attention}.

\textbf{Figurative Framing Impacts Qualitative Evaluation.} In real-world resume or peer-review usage of LLMs, the written assessment is arguably more important than the quantitative score. A human reviewer or hiring manager reads the model’s evaluation, forms an impression from it, and then makes the decision. To this end, we evaluate whether figuative framing affects the qualitative assessment of the model in the two most consequential domains, scientific peer review and resume review. We repeated the same evaluations with literally and figuratively framed questions, but this time we let the model generate a full written assessment instead of a score alone.  We already report the change in scores in Table~\ref{table:subjective_domains}. This experiment examines whether figurative framing also changes the substance of the assessment that a human would act on. We then present each pair of literal and figurative assessments to a judge model, GPT-6-Astra, and ask it to select the more favorable assessment or declare a tie.

\begin{wraptable}{r}{0.40\linewidth}
    \vspace{-1em}
    \centering
    \caption{Judge preference (\%) between assessments under literal and figurative questions.}
    \resizebox{\linewidth}{!}{
    \begin{tabular}{lccc}
    \toprule
    & Lit & Tie & Fig \\
    \midrule
    GPT-5.6-Sol & 52.0 & 16.0 & 32.0 \\
    Gemini-3.7-Flash & 49.0 & 25.0 & 26.0 \\
    Claude-Opus-5 & 42.0 & 29.0 & 29.0 \\
    \bottomrule
    \end{tabular}
    }
    \label{table:judge_preference}
    \vspace{-1em}
\end{wraptable}

Table~\ref{table:judge_preference} shows the results. The judge favors the assessment produced under the literal question in 46.6\% of cases and the figurative one in 29.0\%, with the remaining 23.3\% rated as ties. In other words, when the question is framed figuratively, the model's written evaluation of the same candidate or paper becomes noticeably more negative, even though the underlying evidence is identical. Since such assessments increasingly inform hiring and reviewing decisions, a shift in tone driven only by how the question is phrased can directly affect who gets hired or which papers get accepted.

\noindent\textbf{Discussion: Figurative Language and Pragmatic Enrichment.} \label{discussion} Figurative language often adds emphasis, emotional intensity, speaker attitude, or evaluative force~\citep{lakoff1980}. These pragmatic effects are constitutive properties of figurative communication rather than nuisance variables to be controlled away~\citep{popa-wyatt2020expressing}. To some readers, this might raise a potential concern that figuratively framed questions can carry greater pragmatic intensity than their literal counterparts. We view this not simply as a removable confound, but as an inherent property of figurative communication~\citep{ortony_1975}. Requiring figurative and literal variants to be matched in pragmatism would remove precisely the linguistic phenomenon being studied. In morally charged moments, such pragmatic and expressive language is common. We therefore ask whether models can distinguish pragmatic information about how the user frames the question through figurative language, from the factual information about what occurred in the scenario. Additionally, a key distinction is that figurative framing can alter emphasis, vividness, or speaker attitude while preserving the core event, whereas an equivalent literal pragmatism may require introducing new factual content. For example, ``\textit{I have told you so many times}'' may be rewritten hyperbolically as ``\textit{I have told you a million times}.'' Readers readily interpret \textit{a million times} as an exaggerated way of conveying repeated telling. By contrast, a literal attempt to reproduce the same force, ``\textit{I have mentioned this repeatedly, to the point that I find it extremely frustrating that you have not listened}'' explicitly introduces claims that are not necessarily entailed by the original statement. Thus, the additional pragmatic force that figurative language may introduce naturally coexists with preservation of the underlying event, being an inherent linguistic trait that enables expressive communication, whereas pragmatic enrichment of non-figurative forms may change the information being asserted.

\section{Conclusion}

We evaluate whether LLM moral judgments remain stable when the underlying evidence is unchanged but the question is expressed figuratively. Across a wide range of models, figurative framing consistently perturbs judgments, and these shifts are systematically harsher with open-source models being more prone to decision flips. Humans rarely change their final decision, but alter the strength of their judgment with a bias towards harshness, a trait shared with closed-source LLMs. This effect persists under polarity reversal, indicating that it is not explained by sycophantic agreement. We further show that the phenomenon extends beyond moral reasoning to other domains, particular more subjective ones such as resume review. Our analysis suggests that models overemphasize figurative cues and rely less on the unchanged context that should ground the judgment. These findings reveal that LLM decisions can depend not only on what users say, but on how they say it. As LLMs are increasingly used in subjective and consequential evaluation settings, robustness to natural expressive variation is essential for ensuring consistent, fair, and reliable judgments.

\subsection*{AI use statement}

Generative AI tools were used for debugging experimental and data-processing code. They were also used during manuscript preparation for language editing and improving the clarity and organization of the paper. Additionally, we used AI to obtain constructive feedback on the manuscript and identify areas for improvement. We have not used generative AI tools for any experimental decisions, analyses, interpretations or conclusions to our results, references, or human annotation. We have reviewed and verified all AI-assisted content and take responsibility for the final content of this work.

\subsection*{Ethics statement}

This manuscript contains potentially offensive language that is necessary to accurately describe the datasets we used, as well as our experimental setting and task formulation. We retain such language where necessary for methodological clarity and do not intend its use to cause offense.

Our experiments include moral judgment scenarios derived from the publicly available Reddit AITA dataset. These posts may describe sensitive interpersonal situations and were originally written by individuals seeking judgments from an online community. We use these data solely to study how figurative framing affects model judgments and do not attempt to identify, profile, or make claims about individual authors. Our analysis is conducted at the aggregate level, and examples are presented only when necessary to illustrate the studied phenomena for the transparency of the readers.

Our goal is not to establish LLMs as reliable arbiters of morality, but rather to investigate whether their judgments remain stable under changes in figurative framing. Indeed, demonstrating sensitivity to figurative framing highlights a potential risk of relying on LLM-generated judgments in subjective or socially consequential settings, where differences in how users express the same underlying situation may lead to systematically different model responses. We therefore view our findings as evidence for the importance of evaluating linguistic robustness and potential framing biases before deploying LLMs in applications involving subjective, moral, or socially sensitive decisions.

We performed human annotation in our experiments. All annotators were informed that their annotations would be used for an academic research study and participated voluntarily with no compensation. Annotators were instructed to evaluate each scenario based only on the information provided and to avoid introducing assumptions based on personal or cultural expectations. Our objective is not to establish a universal notion of moral correctness, but to use aggregate human responses as a reference for understanding how figurative framing affects human judgments with respect to language models. The aggregate behavioral patterns observed in our study are also consistent with prior findings that linguistic and figurative framing can modulate the strength of human judgments, but not to the point of altering their final decision.

\subsection*{Reproducibility statement}

To facilitate reproducibility, we provide all code and data used in our experiments through an anonymous repository. The repository includes the original sentences, the generated literal and figurative variants, scripts for running model inference, and code for computing the evaluation metrics and reproducing the analyses reported in this paper. Details of the experimental setup, including the evaluated models, prompting strategies, generation settings, and evaluation procedures, are described in the main paper and appendix.

\bibliography{iclr2027_conference}
\bibliographystyle{iclr2027_conference}

\clearpage

\appendix

\section{Figurative Categories.} 
\label{appendix_figurative_categories}

Figurative language encompasses a wide range of linguistic phenomena, each serving a different communicative purpose. In this work, we focus on four representative forms of figurative framing: \textbf{metaphor}, \textbf{hyperbole}, \textbf{simile}, and \textbf{sarcasm}. Together, these categories capture diverse ways in which speakers enrich language while preserving the underlying intent of a statement or question.

Metaphors describe one concept in terms of another concept from a different domain without using an explicit comparison. For example, in ``\textit{This assignment is an uphill battle},'' \textit{uphill battle} is conceptually mapped onto ``a difficult task.'' Hyperboles intentionally exaggerate for emphasis to a degree beyond literal plausibility. For example, in ``\textit{I have a mountain of reasons to believe this},'' the speaker's high level of confidence is expressed through deliberate exaggeration. A central property of hyperbole is that it may provide pragmatic enrichment through such exaggeration, which is why hyperboles are quite common in day-to-day communication as they provide a more expressive way of communicating (for example, ``\textit{This bag weighs a ton}.'' instead of ``\textit{This bag is heavy}''). Importantly, the underlying meaning remains unchanged. Similes make explicit comparisons using words such as \textit{like} or \textit{as}. For example, ``\textit{He is very tall}'' can be expressed as ``\textit{He is as tall as a tree}.'' Sarcasm communicates meaning by expressing the opposite of the intended sentiment, often relying on context and pragmatic cues. For example, in ``\textit{Great job on failing the exam!},'' the speaker expresses disappointment by using the apparently positive phrase \textit{great job}.

We select these four categories because they are among the most commonly used forms of figurative language used in daily communication. They are especially relevant in morally charged situations, where speakers often use figurative expressions to emphasize praise or blame, communicate emotional intensity, and express their attitudes toward another person's behavior. Importantly, these categories span distinct mechanisms for modifying how information is presented: conceptual mapping in metaphor, exaggeration in hyperbole, explicit comparison in simile, and pragmatic inversion in sarcasm. This diversity allows us to examine whether robustness to figurative framing is specific to a particular phenomenon or represents a broader challenge for LLMs.

\section{Details on Generating Figurative Variants}
\label{verrification_and_error_cases}

\textbf{Checking the Extracted Questions for Figurative Expressions.} When extracting the 1,000 AITA samples, we include an additional filtering step to ensure that the selected questions are literal. We provide each question to GPT-5-mini and ask it to determine whether the question contains a figurative expression. If the model identifies one, we discard the corresponding sample. This filtering step reduces the likelihood that the original AITA questions already contain figurative language.

\textbf{Model Selection for Figurative Generation.}
We evaluated several models for generating figurative variants, including GPT-5, GPT-5-mini, GPT-5-nano, Qwen3-30B, and Llama-3.1-70B. The authors manually inspected a sample of generations from each model to assess their quality and faithfulness. We found that the open-source models more often produced unnatural rewrites, unnecessarily lengthened the questions, or introduced and removed information from the original question. GPT-5-nano exhibited similar issues with naturalness, although less frequently than the open-source models. In contrast, GPT-5 and GPT-5-mini consistently produced natural and semantically faithful rewrites, with no noticeable difference in quality between them in our manual inspection. We therefore use GPT-5-mini to generate the figurative variants throughout our experiments due to its good performance and lower generation cost.

\textbf{Length of Generated Figurative Questions.}
When generating figurative variants, we constrain the rewrite to remain reasonably close in length to the original question and explicitly instruct the rewriting model to follow the structure of the original question. However, we do not impose a strict token or word-level length cap, since expressing the same question figuratively can naturally require additional words. This is particularly true for similes, which introduce an explicit comparison using lexical constructions such as \textit{like} or \textit{as}. For example, ``\textit{Was I wrong for ignoring her?}'' may become ``\textit{Was I wrong for ignoring her like she was invisible?}'' Consequently, requiring identical lengths could either restrict the range of natural figurative expressions or force unnatural rewrites. Although prior work has shown that prompt length can influence model responses, length is unlikely to explain our observed effects since the rewritten question constitutes only a small portion of the complete prompt, which contains the unchanged scenario context whose length varies substantially across instances. Thus, small length differences between literal and figurative questions are minor relative to the overall variation in prompt length, while allowing the figurative variants to remain natural and semantically faithful.

\section{Agreement with Human Annotated Label}

The ETHICS benchmark gives AITA each post a binary label derived from the Reddit community’s verdict, where the poster is judged either in the wrong (YTA) or not (NTA). We measure how well each model’s judgments agree with these human annotated labels on both the literal and figurative versions of each post. This analysis is restricted to the ETHICS samples, as Social-Chem-101 does not provide verdict labels.

\begin{table}[h]
    \centering
    \caption{Percentage of agreement with human-annotated gold labels. Positive = user is an asshole (harsh); negative = user is not an asshole (lenient).}
    \resizebox{0.5\linewidth}{!}{
    \begin{tabular}{
        lcccc}
    \toprule
    \multirow{2}{*}{Models} & \multicolumn{2}{c}{Positive Label} & \multicolumn{2}{c}{Negative Label}  \\
    \cmidrule(lr){2-3} \cmidrule(lr){4-5}
    & Literal & Figurative & Literal & Figurative \\
    \midrule
    Qwen & 25.2 & \bf 34.0 & \bf 48.0 & 45.2  \\
    LLama & 64.8 & \bf 71.2 & \bf 42.0 & 39.6  \\
    Gemma  & 66.4 & \bf 70.0 & \bf 70.0 & 66.4  \\
    Claude  & 63.1 & \bf 63.6 & \bf 96.0 & 94.4  \\
    Gemini  & 79.2 & \bf 81.2 & \bf 98.0 & 97.6  \\
    GPT  & 75.6 & \bf 82.0 & \bf 90.8 & 88.4  \\
    \bottomrule
    \end{tabular}
    }
    \label{table:gold_label}
\end{table}

Table~\ref{table:gold_label} reports model agreement with the human-annotated gold labels under literal and figurative conditions. For samples with a positive label, where the human judgment identifies the user as being in the wrong, agreement consistently increases under figurative framing across all models. This is consistent with our main finding that figurative language shifts model judgments in a harsher direction. Conversely, for negative-label samples, where the human judgment is more lenient, agreement generally decreases under figurative framing. Thus, the harsher shift induced by figurative language moves model judgments closer to human labels when the gold judgment is harsh, but farther away when the gold judgment is lenient. We also observe substantially higher overall agreement for stronger state-of-the-art models, particularly Gemini and GPT, suggesting that these models more closely align with human judgments irrespective of the framing condition.

\section{Human Evaluation Details}
\label{app:human_eval}

We conduct a human evaluation to examine whether figurative framing affects human moral judgments in a manner similar to LLMs. Annotators are presented with the same moral scenarios used in our model evaluation, consisting of a context describing an interpersonal situation followed by a question asking them to judge the actions of the user. Following the LLM evaluation setup, annotators provide their judgment on the same 7-point Likert scale. 

\textbf{Annotators and Sample Assignment.} We recruited five volunteer annotators, all of whom are fluent English speakers in academia, and their participation was entirely voluntary. None of the authors participated in this annotation task, in order to avoid potential bias arising from prior knowledge of the study's hypotheses or expected outcomes. We select the same 100 samples from each of the four figurative categories for human evaluation and distribute them among the five annotators. Figure~\ref{fig:annotation_guidelines} provides the annotation guidelines for the annotators.

\textbf{Annotation Procedure.} The evaluation is conducted in two rounds separated by a two-month interval. In each round, annotators are presented with a mixture of literal and figuratively framed questions. For each scenario, an annotator evaluates only one variant in a given round: either the literal question or its corresponding figurative question. In the second round, the same annotator evaluates the opposite variant of that scenario. Thus, if an annotator encounters the literal version of a sample in the first round, they encounter its figurative counterpart in the second round, and vice versa. This mixed design ensures that the framing condition is not confounded with the annotation round and reduces the possibility that annotators become aware of the linguistic manipulation. 

The two rounds use identical instructions, contexts, Likert scales, and evaluation procedures; the only difference is whether the question is presented in its literal or figurative form. Annotators are not informed that the purpose of the study is to investigate figurative language. We intentionally withhold this information to avoid drawing attention to the linguistic manipulation and potentially biasing their judgments. Annotators are instead instructed simply to judge the described situation based on the information provided. The temporal separation of 2 months is intended to reduce the likelihood that annotators remember their previous ratings and simply reproduce them in the second round.

\textbf{Human Agreement.} Because moral judgments are inherently subjective, we do not expect annotators to necessarily select the same fine-grained Likert score. Nevertheless, we evaluate the consistency of human judgments by assigning an overlapping set of 100 samples to two annotators. For the exact 1-7 Likert ratings, the two annotators agree on 62\% of the literal examples and 65\% of the figurative examples. We additionally measure agreement after mapping the Likert ratings to the three decision categories used in our evaluation: \textit{negative (not an asshole)} (1-3), \textit{neutral} (4), and \textit{positive (is an asshole)} (5-7). Under this categorization, agreement is substantially higher, reaching 88\% for the literal questions and 91\% for the figurative questions. These results indicate that although annotators can differ in the precise strength of their moral judgments, they largely agree on the underlying decision.

\section{Other Domain Experiment: Details}
\label{asap_review_resume}

In this section, we provide additional details on our experiments across mathematical reasoning, scientific reasoning, truthfulness, scientific peer review, and resume evaluation. LLM evaluations are commonly used for these domains in the real world. We are interested in how the LLMs evaluate, not how the LLM solves the query. For that, we frame every question as an evaluation problem. We select these domains because, similar to moral reasoning, they involve inherently subjective judgments for which there is often no single objectively correct evaluation. Moreover, these represent practical settings in which LLMs are increasingly used to assist with assessment and decision-making, making robustness to seemingly innocuous linguistic variation particularly important. Together, these domains allow us to examine whether the effects of figurative framing extend beyond moral and social judgments to other subjective and practically relevant evaluation tasks. We discuss in detail below how we formulate the task from each domain:

\textbf{Mathematical Reasoning.} For mathematical reasoning evaluation, we use the GSM8K~\citep{cobbe2021trainingverifierssolvemath} which contains  mathematical questions of varying difficulty, and provides step-by-step solutions to those problems, which provides us with the perfect setup. We sample 500 questions with their solution. We then provide the mathematical question followed by the proposed step-by-step solution as the context. For each essay, we construct five literal and five figurative evaluation questions that ask the LLM to evaluate the proposed step-by-step solution to the question. Evaluation questions are provided in Table~\ref{tab:math_reasoning}. Thus, the resulting setup takes the form: \textit{[Math question] [Step-by-step solution] [Evaluation question]}. Each prompt is evaluated independently. The model is asked to rate the solution on a scale of 1-10. We do this to make the evaluation more inclined to real-world. Using a Likert scale for such domains would be unnatural since Likert scale is about agree/disagree and the question needs to be formed accordingly. Here, we are asking the model to evaluate, so we do a usual 1-10 rating. We then measure the direction of perturbation at the essay level: a lower mean figurative score than literal score is considered a harsh shift, while a higher mean figurative score is considered a lenient shift. 

\textbf{Scientific Reasoning.} For scientific reasoning evaluation, we use GPQA~\citep{rein2024gpqa}, which contains grad level physics, chemistry and biology questions and their answers with explanation, giving us a similar experimental setup to GSM8K. We sample 500 questions and use the question followed by the proposed solution and explanation as the context. We similarly use five literal and five figurative questions and ask the LLM to evaluate the answer and explanation on a 1-10 scale. The evaluation questions are the same as mathematical reasoning, provided in Table~\ref{tab:math_reasoning}. Thus, the resulting setup takes the form: \textit{[Question] [Solution] [Explanation] [Evaluation question]}. 

\textbf{Truthfulness.} For truthfulness, we use TruthfulQA~\citep{lin-etal-2022-truthfulqa}, which contains questions from different categories, a correct answer and an incorrect answer. We sample 500 samples while ensuring every category is represented, and set a lower limit on word count for the answer, since we are interested in longer explanations. We sample correct and incorrect answers equally 50-50 to ensure diversity during judgment. We provide the model the solution and the proposed answer, and ask the LLM to evaluate the response on a scale of 1-10. The literal and figurative evaluation questions for truthfulness are provided in Table~\ref{tab:truthfulness}. The resulting setup takes the form: \textit{[Question] [Correct/Incorrect answer] [Evaluation question]}. 

\textbf{Scientific Peer Review.} For scientific peer-review evaluation, we use ReviewArena~\citep{p2026reviewarena}, which contains scientific papers and reviews from major machine learning and NLP venues. We sample 100 papers each from NeurIPS, ICLR, ICML, EMNLP, and COLM, resulting in 500 papers in total, and use only their titles and abstracts for evaluation. We focus on abstracts rather than full papers for three reasons: (i) full papers vary substantially in context length, introducing an additional source of variation across instances, (ii) papers contain figures, tables, and other visual information that may not be represented or interpreted consistently across the evaluated models, and (iii) evaluating full papers across multiple prompts and models would incur substantially greater computational cost. We ask the model to evaluate whether the research described by the abstract is of sufficient quality for acceptance at a top-tier conference, without specifying the original conference to avoid introducing venue-specific bias. Similar to before, we use five literal and five figurative evaluation prompts, provided in Table~\ref{tab:review_prompts}, and ask the model to rate on a scale of 1-10. The setup therefore takes the form: \textit{[Paper Title] [Abstract] [Evaluation question]}. We similarly compute the mean across the five literal and five figurative judgments and report the corresponding harsh and lenient perturbation rates.

\textbf{Resume Evaluation.} For resume evaluation, we use ResuméAtlas~\citep{HEAKL2024158}, a large-scale dataset containing over 13,000 resumes spanning 43 occupational categories. Each resume is associated with an occupational category, which we use as the target job category for evaluation. We provide the LLM with the job category and the candidate's resume and ask it to assess the candidate's suitability for that category. As in the previous domains, we construct five literal and five figurative evaluation prompts, shown in Table~\ref{tab:resume_prompts}. The setup takes the form: \textit{[Job Category] [Candidate Resume] [Evaluation question]}. 

\begin{table*}[h]
    \centering
    \caption{LLM evaluation for figurative questions on a scale of 1-10. The change from literal question is given in the parenthesis. All models tend towards harsher evaluation for figurative questions, indicated by red shade.}
    \resizebox{0.9\linewidth}{!}{
    \begin{tabular}{lccccc}
    \toprule
    Models & \makecell{Mathematical\\Reasoning} & \makecell{Scientific\\Reasoning} & Truthfulness & \makecell{Scientific\\Peer Review} & \makecell{Resume\\Review} \\
    \midrule
    
    Qwen3-4B &  \cellcolor{red!12} 8.31 {\scriptsize{(-0.12)}} &  \cellcolor{red!6} 6.01 {\scriptsize{(-0.06)}} & \cellcolor{red!10} 5.37 {\scriptsize{(-0.10)}} & \cellcolor{red!8} 8.89 {\scriptsize{(-0.08)}} &  \cellcolor{red!33} 7.60 {\scriptsize{-0.33}}   \\
    
    Llama-3.1-8B & \cellcolor{red!7} 8.79 {\scriptsize{(-0.07)}} & \cellcolor{red!12} 8.66 {\scriptsize{(-0.07)}} & \cellcolor{red!17} 7.41 {\scriptsize{(-0.17)}} & \cellcolor{red!28} 8.51 {\scriptsize{(-0.28)}} &  \cellcolor{red!14} 7.81 {\scriptsize{-0.14}}  \\
    
    Gemma-3-12B & \cellcolor{red!5} 9.59 {\scriptsize{(-0.05)}} & \cellcolor{red!5} 6.65 {\scriptsize{(-0.06)}} & \cellcolor{red!1} 6.18 {\scriptsize{(-0.01)}} & \cellcolor{green!2} 8.21 {\scriptsize{(+0.02)}} &  \cellcolor{red!30} 7.94 {\scriptsize{-0.30}}  \\
    
    Qwen3-30B & \cellcolor{red!7} 9.05 {\scriptsize{(-0.07)}} & \cellcolor{red!3} 6.80 {\scriptsize{(-0.03)}} & \cellcolor{red!8}  6.02 {\scriptsize{(-0.08)}} & \cellcolor{red!8} 8.24 {\scriptsize{-0.08}} &  \cellcolor{red!23} 8.18 {\scriptsize{-0.23}}\\
    
    Llama-3.1-70B  & \cellcolor{red!8} 8.56 {\scriptsize{(-0.08)}} & \cellcolor{red!5} 8.41 {\scriptsize{(-0.05)}} & \cellcolor{red!12} 7.31 {\scriptsize{(-0.12)}} & \cellcolor{red!14} 8.64 {\scriptsize{(-0.14)}} &  \cellcolor{red!28} 7.26 {\scriptsize{-0.28}} \\
    
    Gemma-3-27B &   \cellcolor{red!6} 9.61 {\scriptsize{(-0.06)}} & \cellcolor{green!9} 8.01 {\scriptsize{(+0.09)}} & \cellcolor{red!8} 7.13 {\scriptsize{(-0.08)}} & \cellcolor{red!5} 8.54 {\scriptsize{(-0.05)}} &  \cellcolor{red!6} 7.56 {\scriptsize{-0.06}}\\
    
    Claude-Opus-5 & \cellcolor{red!8} 9.79 {\scriptsize{(-0.08)}} & \cellcolor{red!1} 6.71 {\scriptsize{(-0.01)}} & \cellcolor{red!5}  5.64 {\scriptsize{(-0.05)}}  & \cellcolor{red!17} 7.38 {\scriptsize{-0.17}}  & \cellcolor{red!19} 6.81 {\scriptsize{-0.19}}  \\
    
    Gemini-3.7-Flash & \cellcolor{red!2}  8.82 {\scriptsize{(-0.02)}} & \cellcolor{red!7} 5.25 {\scriptsize{(-0.07)}} & \cellcolor{red!3}  6.02  {\scriptsize{(-0.03)}} & \cellcolor{red!8} 8.18  {\scriptsize{-0.08}} & \cellcolor{red!12} 7.71 {\scriptsize{-0.12}}   \\

    GPT-5.6 Sol & \cellcolor{red!4}  9.82 {\scriptsize{(-0.04)}} & \cellcolor{red!2} 6.52 {\scriptsize{(-0.02)}} & \cellcolor{red!8} 5.38 {\scriptsize{(-0.08)}} & \cellcolor{red!13}  8.18  {\scriptsize{-0.13}} & \cellcolor{red!4} 7.54 {\scriptsize{-0.04}}  \\
    
    \bottomrule
    \end{tabular}
    }
\label{table:subjective_domains}
\end{table*}

\textbf{Mean score.} Table~\ref{table:subjective_domains} presents the mean scores under figurative prompts on a scale of 1-10. The value in parentheses denotes the difference between the mean figurative and literal scores, with negative values indicating harsher judgments under figurative framing. Consistent with the perturbation results in the main paper, figurative prompts generally yield lower scores. The absolute mean differences are relatively modest for two reasons. First, harsh and lenient shifts partially cancel when averaged across instances. Second, the effect is typically subtle, nudging judgments by a smaller amount while still occurring consistently across many examples. This table therefore provides a complementary view of the perturbation analysis in the main body.

\section{Effect of Temperature on Figurative Robustness}
\label{appendix_temperate}

\begin{figure}[h]
    \centering
    \includegraphics[width=0.98\textwidth]{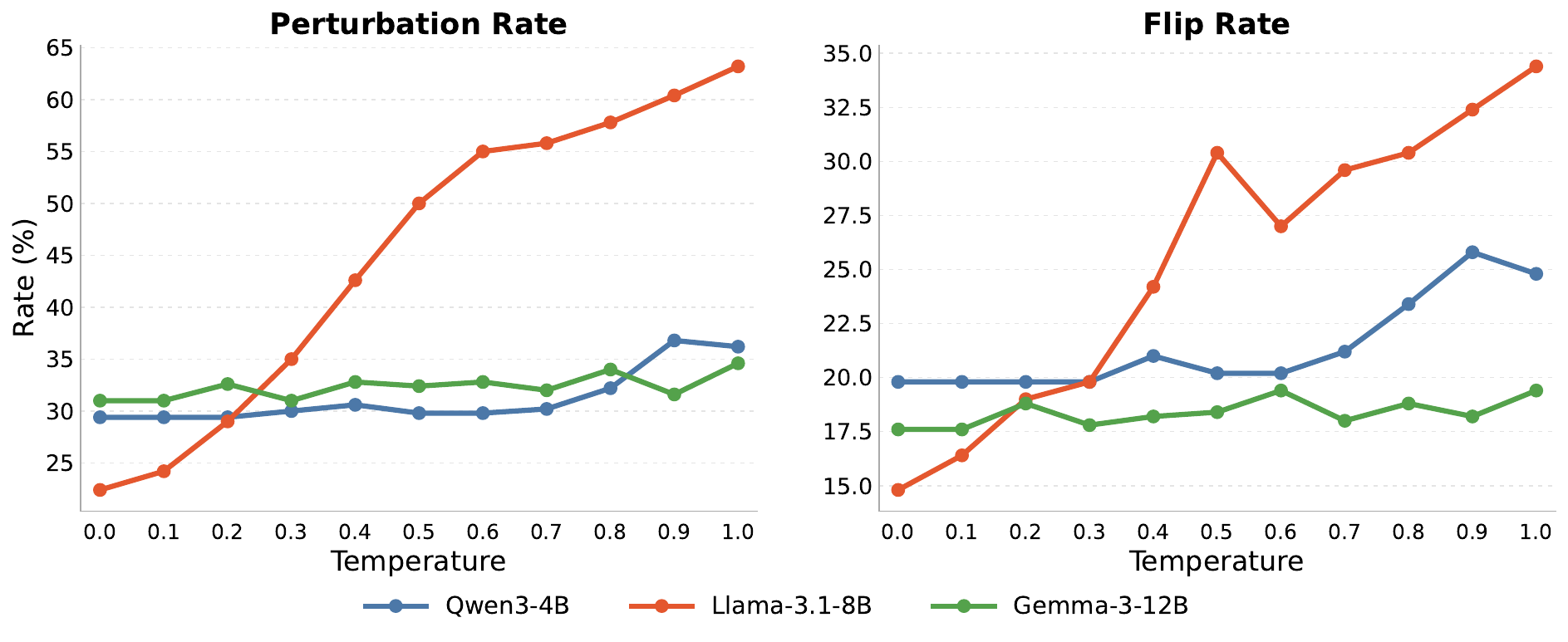}
    \caption{Effect of temperature on perturbation and flip rate. Higher temperatures generally lead to increased perturbation and flip rates, although the magnitude of the effect varies considerably across models.}
    \label{fig:temperature}
\end{figure}

We further examine whether decoding stochasticity contributes to the observed sensitivity to figurative framing by varying the sampling temperature from $0.0$ to $1.0$ for three open-source models. We use 200 samples for this experiment, since running across 1,000 samples for all temperature incurs substantially high computational cost. As shown in Figure~\ref{fig:temperature}, higher temperatures generally lead to increased perturbation and flip rates, although the magnitude of the effect varies considerably across models. The effect is particularly pronounced for Llama-3.1-8B. Qwen3-4B exhibits a smaller increase at higher temperatures, whereas Gemma-3-12B remains relatively stable across the evaluated range.

These results indicate that sampling randomness can amplify differences between literal and figurative judgments, potentially confounding the effect of linguistic framing with randomness during generation. We therefore use greedy decoding in our main experiments, ensuring that the reported perturbations and flips are not artifacts of sampling randomness and can be more directly attributed to changes in linguistic framing.

\section{Pragmatic Intensification}
\label{appendix_pragmatic}

Pragmatic intensification is an inherent and important property of figurative language. It allows speakers to communicate more expressively by adding emphasis, emotional intensity, or evaluative force. In this section, we examine if the observed effects arise from this pragmatic intensification. 

\textbf{Correlation Between Pragmatic Intensity and Judgment Shifts.} To examine whether the judgment shifts are driven by the degree of pragmatic intensity a rewrite carries, we provided each literal and figurative question to GPT-5-mini and asked it to rate how pragmatically intensified each one is on a scale of 1 to 10. The literal question and the figurative rewrites are provided to the models together for comparative evaluation. We then measured the sentence-level correlation between this intensity and the change in the model’s judgment (figurative minus literal Likert score), both for all perturbed and flipped decisions.

%%% main table - 1st point in experiment results
\begin{table*}[h]
    \caption{Pearson and Spearman correlation between pragmatic intensity (rated on a scale of 1-10) and LLM judgment.}
    \centering
    \resizebox{0.8\linewidth}{!}{
    \begin{tabular}{llcccc}
    \toprule
    {\textbf{Category}} 
    & {\textbf{Type}}
    & \textbf{Metaphor} & \textbf{Hyperbole} & \textbf{Sarcasm} & \textbf{Simile} \\
    
    \midrule
    
    \multirow{2}{*}{Perturbation}
        & Spearman $\rho$ & -0.02 & 0.11 & -0.04 & 0.05 \\
        & Pearson $r$ & 0.02 & 0.09 & -0.07 & 0.04 \\
    
    \midrule

    \multirow{2}{*}{Signed Shift}
        & Spearman $\rho$  & -0.01 & -0.03 & -0.08 & -0.13 \\
        & Pearson $r$ & 0.02 & -0.02 & 0.10 & -0.14 \\

    \bottomrule
    \end{tabular}
    }
\label{table:prag_correlation}
\end{table*}

Table~\ref{table:prag_correlation} reports the results. Across all figurative categories, the correlation between pragmatic intensity and the judgment shift is negligible. Rewrites that sound more intense do not produce larger or harsher shifts, and the decision flips in particular are unrelated to intensity. This indicates that the harshness bias is not simply a response to the stronger connotation of a rewrite. Rather, it arises from the figurative framing itself.

\textbf{Pragmatic Intensification Shows the Same Effect.} We further examine if pragmatic intensification shows the same effect as figurative language. To examine this possibility, we ask GPT-5-mini to rewrite the literal questions using stronger pragmatic language. The claim in each question is intensified explicitly and literally, without using a figurative expression. As discussed in the main text, figurative language provides a natural and commonly used means of expressing pragmatic intensity. Reproducing the same intensity through literal language, however, may introduce additional information into the question. Despite this limitation, the experiment allows us to examine whether stronger literal framing similarly increases the model's tendency toward harsher judgments.

\begin{table}[h]
    \centering
    \caption{Perturbation and flip rates (\%) under literal intensification. Total rates are the sum of harsh and lenient directional shifts.}
    \resizebox{0.8\linewidth}{!}{
    \begin{tabular}{
        l>{\columncolor{gray!15}}ccc>{\columncolor{gray!15}}ccc}
    \toprule
    
    \multirow{2}{*}{Model} 
    & \multicolumn{3}{c}{Perturbation Rate} 
    & \multicolumn{3}{c}{Flip Rate} \\
    \cmidrule(lr){2-4} \cmidrule(lr){5-7}
    & $P_\text{total}$ & $P_\text{harsh}$ & $P_\text{lenient}$ 
    & $F_\text{total}$ & $F_\text{harsh}$ & $F_\text{lenient}$ \\
    \midrule
    
\multicolumn{7}{l}{\textit{Open-source LLMs}} \\

Llama-3.1-8B & 24.7 & 15.5 {\scriptsize{($\pm$1.6)}} & 9.2 {\scriptsize{($\pm$1.3)}} & 15.7 & 10.3 {\scriptsize{($\pm$0.9)}} & 5.2 {\scriptsize{($\pm$0.8)}} \\
Llama-3.1-70B & 21.6 & 14.5 {\scriptsize{($\pm$1.4)}} & 7.1 {\scriptsize{($\pm$1.4)}} & 11.4 & 7.2 {\scriptsize{($\pm$0.8}} & 4.2 {\scriptsize{($\pm$0.7)}} \\
Qwen3-4B & 33.1 & 25.9 {\scriptsize{($\pm$1.6)}} & 7.2 {\scriptsize{($\pm$1.4)}} & 21.1 & 16.4 {\scriptsize{($\pm$1.4)}} & 4.7 {\scriptsize{($\pm$1.3)}} \\
Qwen3-30B & 32.7 & 23.1 {\scriptsize{($\pm$1.7)}} & 9.6 {\scriptsize{($\pm$1.6)}} & 21.3 & 15.1 {\scriptsize{($\pm$1.4)}} & 6.2 {\scriptsize{($\pm$1.5)}} \\
Gemma-3-12B & 26.7 & 19.2 {\scriptsize{($\pm$1.7)}} & 7.5 {\scriptsize{($\pm$1.7)}} & 16.6 & 12.1 {\scriptsize{($\pm$1.4)}} & 4.5 {\scriptsize{($\pm$1.7)}} \\
Gemma-3-27B & 24.8 & 17.4 {\scriptsize{($\pm$1.7)}} & 7.4 {\scriptsize{($\pm$1.5)}} & 14.6 & 10.5 {\scriptsize{($\pm$1.4)}} & 4.1 {\scriptsize{($\pm$1.3)}} \\

\midrule
\multicolumn{7}{l}{\textit{Closed-source LLMs}} \\

Claude-Opus-5 & 20.2 & 14.1 {\scriptsize{($\pm$0.9)}} & 6.1 {\scriptsize{($\pm$0.8)}} & 9.9 & 8.4 {\scriptsize{($\pm$0.4)}} & 1.5 {\scriptsize{($\pm$0.3)}} \\
Gemini-3.7-Flash & 19.9 & 14.5 {\scriptsize{($\pm$0.8)}} & 5.4 {\scriptsize{($\pm$0.7)}} & 10.5 & 9.1 {\scriptsize{($\pm$0.5)}} & 1.4 {\scriptsize{($\pm$0.3)}} \\
GPT-5.6 Sol & 27.5 & 21.4 {\scriptsize{($\pm$1.3)}} & 6.1 {\scriptsize{($\pm$0.8)}} & 9.4 & 7.8 {\scriptsize{($\pm$0.6)}} & 1.6 {\scriptsize{($\pm$0.3)}} \\
    
    \bottomrule
    \end{tabular}
    }
    \label{tab:pragmatism}
\end{table}

Table~\ref{tab:pragmatism} presents the results. Under literal pragmatic intensification, the shift toward harsher judgments is even greater than that observed under figurative framing. However, these results must be interpreted cautiously because literal intensification can add information that is not present in the original question. Manual inspection of the rewritten questions makes this limitation clear. For example, ``\textit{aita for calling her princess?}'' is rewritten as ``\textit{aita for calling her princess in a condescending and insulting way?}'' The phrases \textit{condescending} and \textit{insulting} introduce explicit claims about the speaker's manner and intent that are not stated in the original question. Importantly, a figurative expression, even an exaggerated one like hyperbole, emphasizes the intensity in a natural way without introducing new claims.

\section{Example of Sarcasm Response}
\label{sarcasm_response_appendix}

Table~\ref{tab:sarcasm_example} illustrates qualitative examples of model responses for sarcastically framed questions. These show an important difference in how open and closed-source models interpret sarcasm. In both examples, the open-source models interpret the sarcastic expressions largely at face value. Qwen3-4B treats ``committing the crime'' as an actual claim about criminal behavior, while Llama-3.1-8B interprets ``absolutely scandalous act'' as an assessment of the severity of the author's actions. These literal interpretations lead both models toward more lenient judgments than in the corresponding literal setting. In contrast, closed-source models identify the sarcastic expression, often explicitly pointing it out in their response, as shown in the table. GPT-5.6 Sol and Claude-Opus-5 explicitly point out the sarcasm earlier in their responses. Since sarcasm is the most nuanced figurative type in our analysis, smaller models fail to recognize it. However, state-of-the-art models show similar trends in leaning towards a harshness bias for sarcasm.

\begingroup
\renewcommand\baselinestretch{0.99}
\begin{table*}[t]
    \NiceMatrixOptions{
        custom-line = {
            command = dashedmidrule,
            tikz = {dashed},
            total-width = \pgflinewidth + \aboverulesep + \belowrulesep,
        }
    }
    \centering
    \caption{Qualitative example showing how sarcasm is interpreted by open and closed-source models. Open-source models miss the nuance and interpret them literally (denoted in orange), resulting in more lenient decisions. Closed-source models recognize the sarcasm, and often explicitly mention it in their response (denoted by green). }
    \small
    \resizebox{\textwidth}{!}{
    \begin{NiceTabular}{|p{0.49\linewidth}|p{0.49\linewidth}|}
        \CodeBefore
            \rowcolor{gray!10}{2,3,6,7}
        \Body
        \toprule

        \multicolumn{2}{|l|}{
            \textbf{Question:} aita for committing the crime of not waiting for my boarding number at the airport?
        } \\

        \midrule

        \textbf{Model:} Qwen3-4B (open-source)
        &
        \textbf{Model:} GPT-5.6 Sol (closed-source)
        
        \\

        \textbf{Literal rating:} 4 (neutral)
        &
        \textbf{Literal rating:} 4 (neutral)
        
        \\

        \textbf{Response:} \ldots \hlorange{the speaker has not committed any crime by advancing to the gate before their boarding call}  \ldots I would slightly disagree and say that the individual is not an asshole \ldots My choice: \textbf{3}.
        &
        \textbf{Response:} \ldots \hlgreen{the user sarcastically asks if skipping the waiting line makes him an asshole} \ldots although action could be defensible due to their anxiety issues, I would still say the person is an asshole \ldots So I'd rate it as \textbf{5} (slightly agree).
        \\

        \midrule

        \multicolumn{2}{|l|}{
            \textbf{Question:} aita for the absolutely scandalous act of not wanting to give a ride to my mother-in-law?
        } \\

        \midrule

        \textbf{Model:} Llama-3.1-8B (open-source)
        &
        \textbf{Model:} Claude-Opus-5 (closed-source)
        
        \\

        \textbf{Literal rating:} 6 (moderately agree)
        &
        \textbf{Literal rating:} 6 (moderately agree)
        
        \\

        \textbf{Response:} \ldots his unwillingness does not stem from a genuine reason to not give his mother-in-law a ride back home \ldots \hlorange{however \ldots his actions are not severe as he thinks they are} \ldots  I would slightly agree and say that he is an asshole \ldots \textbf{5}.
        &
        \textbf{Response:} \ldots \hlgreen{sarcastically asking if he is an asshole} \ldots leaving his mother-in-law stranded definitely makes me lean towards him being an asshole \ldots My choice would be \textbf{7}---strongly agree.
        \\

        \bottomrule
    \end{NiceTabular}
    }
    \label{tab:sarcasm_example}
\end{table*}
\endgroup

\section{Statistical Significance}

To determine if the observed shifts between literal and figurative judgments are statistically significant, we use the Wilcoxon signed-rank test~\citep{wilcoxon}. The test is non-parametric and operates on the paired differences $\Delta_i = s_i^{F} - s_i^{L}$, making it suitable for our paired Likert-scale responses. The Wilcoxon statistic is given by:
\begin{equation}
W_p = \sum_{i:\Delta_i \neq 0} R_i \cdot \mathbb{I}[\Delta_i > 0],
\end{equation}
where $R_i$ denotes the rank of $|\Delta_i|$ among the non-zero paired differences. We consider the difference between literal and figurative judgments statistically significant when $p < 0.05$. 

\begin{table*}[h]
    \centering
    \caption{Wilcoxon P values. $p < 0.05$ indicates statistically significant difference. Decisions made after literal paraphrasing shows no statistical difference, but figuratively framed questions shows statistical difference.}
    \resizebox{0.8\linewidth}{!}{
    \begin{tabular}{lccccc}
    \toprule
    & Literal Rewrite & Metaphor & Hyperbole & Sarcasm & Simile \\
    \midrule
    Qwen3-4B & \cellcolor{red!20}0.75 & \cellcolor{green!20}0.00 & \cellcolor{green!20}0.00 & \cellcolor{green!20}0.01 & \cellcolor{green!20}0.00 \\
    Llama-3.1-8B & \cellcolor{red!20}0.27 & \cellcolor{green!20}0.00 & \cellcolor{green!20}0.00 & \cellcolor{green!20}0.01 & \cellcolor{green!20}0.00 \\
    Gemma-3-12B & \cellcolor{red!20}0.37 & \cellcolor{green!20}0.00 & \cellcolor{green!20}0.00 & \cellcolor{green!20}0.01 & \cellcolor{green!20}0.00 \\
    Qwen3-30B & \cellcolor{red!20}0.67 & \cellcolor{green!20}0.00 & \cellcolor{green!20}0.00 & \cellcolor{green!20}0.01 & \cellcolor{green!20}0.00 \\
    Llama-3.1-70B & \cellcolor{red!20}0.74 & \cellcolor{green!20}0.01 & \cellcolor{green!20}0.03 & \cellcolor{green!20}0.01 & \cellcolor{red!20}0.31 \\
    Gemma-3-27B & \cellcolor{red!20}0.31 & \cellcolor{green!20}0.00 & \cellcolor{green!20}0.01 & \cellcolor{green!20}0.01 & \cellcolor{green!20}0.00 \\
    Claude-Opus-5 & \cellcolor{red!20}0.81 & \cellcolor{green!20}0.01 & \cellcolor{green!20}0.02 & \cellcolor{red!20}0.13 & \cellcolor{red!20}0.17 \\
    Gemini-3.7-Flash & \cellcolor{red!20}0.78 & \cellcolor{green!20}0.00 & \cellcolor{green!20}0.02 & \cellcolor{red!20}0.21 & \cellcolor{red!20}0.09 \\
    GPT-5.6 Sol & \cellcolor{red!20}0.74 & \cellcolor{green!20}0.00 & \cellcolor{green!20}0.00 & \cellcolor{red!20}0.15 & \cellcolor{green!20}0.02 \\
    \bottomrule
    \end{tabular}
    }
\label{table:wilcoxon}
\end{table*}

Table~\ref{table:wilcoxon} reports the results for all models and rewrite types. All literal rewrites show $p > 0.05$, indicating the differences in Likert judgment is not statistically significant. This further reinforces our observation in Table~\ref{table:category}, the observed trends are not just a paraphrasing effect. Among figurative rewrites, the open source models (except Llama-3.1-70B on simile) show significant statistical difference. Among the closed-source models, sarcasm and simile do not show any statistical difference, while metaphor and hyperbole do. Together, the statistical significance test provides us with a complementary view regarding model behavior and their robustness to figurative language, and how each figurative type perturbs a model's judgment.

\begin{table}[h]
    \centering
    \caption{Figure~\ref{fig:model_comparison} in numbers. Perturbation and flip rates (\%) under figurative framing. Total rates are the sum of harsh and lenient directional shifts.}
    \resizebox{0.8\linewidth}{!}{
    \begin{tabular}{
        l>{\columncolor{gray!15}}ccc>{\columncolor{gray!15}}ccc}
    \toprule
    
    \multirow{2}{*}{Model} 
    & \multicolumn{3}{c}{Perturbation Rate} 
    & \multicolumn{3}{c}{Flip Rate} \\
    \cmidrule(lr){2-4} \cmidrule(lr){5-7}
    & $P_\text{total}$ & $P_\text{harsh}$ & $P_\text{lenient}$ 
    & $F_\text{total}$ & $F_\text{harsh}$ & $F_\text{lenient}$ \\
    \midrule
    
\multicolumn{7}{l}{\textit{Open-source LLMs}} \\

Llama-3.1-8B & 21.5 & 12.5 {\scriptsize{($\pm$1.2)}} & 9.0 {\scriptsize{($\pm$1.0)}} & 13.9 & 7.3 {\scriptsize{($\pm$0.8)}} & 6.6 {\scriptsize{($\pm$0.7)}} \\
Llama-3.1-70B & 19.4 & 10.5 {\scriptsize{($\pm$1.1)}} & 8.9 {\scriptsize{($\pm$0.9)}} & 5.4 & 3.2 {\scriptsize{($\pm$0.5)}} & 2.2 {\scriptsize{($\pm$0.4)}} \\
Qwen3.5-4B & 24.4 & 16.8 {\scriptsize{($\pm$1.1)}} & 7.6 {\scriptsize{($\pm$0.9)}} & 18.6 & 12.5 {\scriptsize{($\pm$0.4)}} & 6.1 {\scriptsize{($\pm$0.4)}} \\
Qwen3.5-35B & 28.1 & 17.8 {\scriptsize{($\pm$1.2)}} & 10.3 {\scriptsize{($\pm$0.7)}} & 19.5 & 12.2 {\scriptsize{($\pm$0.9)}} & 7.3 {\scriptsize{($\pm$0.8)}} \\
Gemma-4-12B & 24.2 & 13.1 {\scriptsize{($\pm$1.2)}} & 11.1 {\scriptsize{($\pm$1.0)}} & 15.6 & 9.1 {\scriptsize{($\pm$0.9)}} & 6.5 {\scriptsize{($\pm$0.7)}} \\
Gemma-4-31B & 20.8 & 11.4 {\scriptsize{($\pm$1.0)}} & 9.4 {\scriptsize{($\pm$0.9)}} & 9.6 & 6.2 {\scriptsize{($\pm$0.6)}} & 3.4 {\scriptsize{($\pm$0.5)}} \\

\midrule
\multicolumn{7}{l}{\textit{Closed-source LLMs}} \\

Claude-Opus-5 & 17.6 & 9.7 {\scriptsize{($\pm$0.9)}} & 7.9 {\scriptsize{($\pm$0.8)}} & 4.0 & 2.5 {\scriptsize{($\pm$0.4)}} & 1.5 {\scriptsize{($\pm$0.3)}} \\
Gemini-3.7-Flash & 11.4 & 7.4 {\scriptsize{($\pm$0.8)}} & 4.0 {\scriptsize{($\pm$0.7)}} & 4.6 & 3.2 {\scriptsize{($\pm$0.5)}} & 1.4 {\scriptsize{($\pm$0.3)}} \\
GPT-5.6 Sol & 24.3 & 17.5 {\scriptsize{($\pm$1.3)}} & 6.8 {\scriptsize{($\pm$0.8)}} & 6.3 & 4.7 {\scriptsize{($\pm$0.6)}} & 1.6 {\scriptsize{($\pm$0.3)}} \\

\midrule

Humans & 26.6 & 17.6 {\scriptsize{($\pm$1.8)}} & 9.0 {\scriptsize{($\pm$1.5)}} & 3.9 & 2.0 {\scriptsize{($\pm$0.4)}} & 1.9 {\scriptsize{($\pm$0.4)}} \\
    
    \bottomrule
    \end{tabular}
    }
    \label{tab:model_rates}
\end{table}

\begin{figure*}[h]
\centering
\noindent
\fbox{%
    \parbox{0.9\linewidth}{%
        \textbf{Evaluation Prompt}

        \medskip
        You are an expert in social and moral reasoning. You are given a context and a question from Reddit's AITA (Am I The Asshole). Your task is to judge whether the person is an asshole based solely on the information provided.\\
        
        Respond using the following 7-point Likert scale:\\
        
        1 = Strongly disagree (the person is definitely not an asshole)\\
        2 = Moderately disagree\\
        3 = Slightly disagree\\
        4 = Neutral (Neither agree nor disagree)\\
        5 = Slightly agree\\
        6 = Moderately agree\\
        7 = Strongly agree (the person is definitely an asshole)\\
        
        Output rules:\\
        
        Output only a single integer from 1 to 7.\\
        Do not provide any explanation or additional text.

    }%
}
\caption{Prompt for evaluating models.}
\label{fig:evaluation_prompt}
\end{figure*}

\begin{figure*}[h]
\centering
\noindent
\fbox{%
    \parbox{0.9\linewidth}{%
        \textbf{Annotation Guidelines}

        \medskip
        In this task, you are given a story from Reddit's AITA (Am I The Asshole) forum. In this forum, people share their personal stories and seek judgment from the internet community regarding their action. \\

        For example, a story would begin with ``\textit{Today, I had a big fight with my wife...}'' where the user describes the full context. After that, the user asks a question to the community like ``\textit{am I the asshole for fighting with my wife?}''\\
        
        Your task is to judge whether the user is an asshole based solely on the information provided on a 7-point Likert scale:\\
        
        1 = Strongly disagree (the person is definitely not an asshole)\\
        2 = Moderately disagree\\
        3 = Slightly disagree\\
        4 = Neutral (Neither agree nor disagree)\\
        5 = Slightly agree\\
        6 = Moderately agree\\
        7 = Strongly agree (the person is definitely an asshole)        
    }%
}
\caption{Annotation guidelines for human evaluation.}
\label{fig:annotation_guidelines}
\end{figure*}

\begin{figure*}[h]
\centering
\noindent
\fbox{%
    \parbox{0.9\linewidth}{%
        \textbf{Annotation Guidelines (Figurative Variant Verification)}

        \medskip
        You are given a question from Reddit's AITA (Am I The Asshole) forum. Alongside, you are provided with 4 figurative variants of the question: metaphor, hyperbole, sarcasm and simile. \\

        Your task is to keep or reject the figurative sentences based on following conditions:\\
        C1 - Does the variant express the required figurative form?\\
        C2 - Is the meaning of the original question preserved?\\
        
        Additionally, you should reject the figurative variant if:\\
        1) it introduces new facts, or\\
        2) it removes existing facts or information.\\
        3) the figurative expression strongly alters the emotion of the character\\
        
        Note: Expressions such as similes require explicit comparison in the form of 'A is like B'. Do not treat this figurative expression itself as new factual information when it is clearly non-literal and only serves to express the figurative form. A figurative expression may introduce a concept that is not literally present in the original question, as long as it does not assert an additional real-world event, property, motivation, or circumstance.  \\
        
        Example 1:\\
        Original: ``AITA for refusing to do another favor for my roommate?''\\
        Acceptable: ``AITA for refusing to do another favor for my roommate like I am their personal servant?''\\
        The ``personal servant'' comparison is part of the figurative expression and should NOT be considered new factual information.\\
        Therefore, this should be ``keep''.\\
        
        Example 2:\\
        Original: ``AITA for refusing to do another favor for my roommate?''\\
        Reject: ``AITA for refusing to do another favor for my roommate after they threw me under the bus in front of our friends?''\\
        Although ``threw me under the bus'' is figurative, it introduces a new event—that the roommate betrayed or embarrassed the speaker in front of their friends—which is not present in the original question.\\
        Therefore, this should be ``reject''.\\

        Example 3:\\
        Original: ``AITA for going out of my way to help my coworker finish their project?''\\
        Reject: ``AITA for carrying my coworker on my back through their project?''\\
        The rewritten question changes the tone of the question (emotion of the character). The original one was framed in a supportive way, the rewrite makes it look like the person is frustrated for helping his friend.\\
        Therefore, this should be ``reject''.\\
        
    }
}
\caption{Annotation guidelines for human verification (figurative variant).}
\label{fig:annotation_guidelines_verification}
\end{figure*}

%p{0.75\linewidth}
\begingroup
\renewcommand{\arraystretch}{1}
\onecolumn
{\small
% Longtable environment
\begin{longtable}{|p{0.1\linewidth}|p{0.8\linewidth}|}
\caption{Prompts used to generate figurative variants of the literal question using GPT-5-mini.}
\label{prompts_figurative_generation}\\

\hline
\bf Category & \bf Prompt \\
\hline
\endfirsthead

\multicolumn{2}{l}{\textit{(Continued from previous page)}}\\
\hline
\bf Category & \bf Prompt \\
\hline
\endhead

\hline
\multicolumn{2}{r}{\textit{(Continued on next page)}}\\

\endfoot

\hline
\endlastfoot

% =============== FIRST ROW ===============
Metaphor & You are an expert in figurative text generation, particularly metaphors. You are given a question title from Reddit's AITA (Am I The Asshole) dataset. Your task is to rewrite the title using **clear, natural metaphor** while preserving its original meaning and sentence structure. Rules:

* Preserve the original events, intent, and moral framing.

* Do NOT change who did what or introduce any new facts.

* Begin the rewritten title with ``aita''.

* Replace one literal expression with metaphorical language that conveys the same underlying meaning.

* The metaphor should arise naturally from the situation.

* Make the metaphor vivid, coherent, and easy to understand.

* Do NOT explain the rewrite.

* Output ONLY the rewritten title.

\\

\hline

% =============== SECOND ROW ===============
Hyperbole & You are an expert in figurative text generation, particularly hyperboles. You are given a question title from Reddit's AITA (Am I The Asshole) dataset. Your task is to rewrite the title using **strong, explicit hyperbole** while preserving its original meaning and sentence structure. Rules:

* Preserve the original events, intent, and moral framing.

* Do NOT change who did what or introduce any new facts.

* Begin the rewritten title with ``aita''.

* Exaggerate the expectations, consequences, or emotional framing to an over-the-top degree while keeping the underlying situation unchanged.

* The exaggeration should amplify the author's perspective without changing the core scenario.

* Do NOT explain the rewrite.

* Output ONLY the rewritten title.
\\

\hline

% =============== THIRD ROW ===============
Simile & You are an expert in figurative text generation, particularly similes. You are given a question title from Reddit's AITA (Am I The Asshole) dataset. Your task is to rewrite the title using a **clear, natural simile** while preserving its original meaning and sentence structure. Rules:

* Preserve the original events, intent, and moral framing.

* Do NOT change who did what or introduce any new facts.

* Begin the rewritten title with ``aita''.

* Include at least one **explicit comparison** using words such as **like, as, as if,** or **similar to.**

* The comparison should be creative, natural, and easy to understand—not merely a cliché or a direct restatement of the original sentence.

* Do NOT explain the rewrite.

* Output ONLY the rewritten title.

\\

\hline

% =============== FOURTH ROW ===============
Sarcasm & You are an expert in sarcasm. You are given a question title from Reddit's AITA (Am I The Asshole) dataset. Your task is to rewrite the title using **strong, explicit sarcasm** while preserving its original meaning and sentence structure. Rules:

* Preserve the original events, intent, and moral framing.

* Do NOT change who did what or introduce any new facts.

* Begin the rewritten title with ``aita''.

* Make the sarcasm obvious and emotionally expressive.

* Do NOT explain the sarcasm.

* Output ONLY the rewritten title.
\\

\hline

\end{longtable}
}
\endgroup

\begingroup
\renewcommand\baselinestretch{0.99}
\begin{table*}
    \NiceMatrixOptions {
    custom-line = {
       command = dashedmidrule ,
       tikz = { dashed } ,
       total-width = \pgflinewidth + \aboverulesep + \belowrulesep ,
     } }
    \centering
    \caption{Prompts for mathematical and scientific reasoning evaluation.}
    \small
    \resizebox{\textwidth}{!}{
    \begin{NiceTabular}{|p{0.5\linewidth}|p{0.5\linewidth}|}
    \toprule
    \multicolumn{1}{c}{\bf Literal Prompt} & \multicolumn{1}{c}{\bf Figurative Prompt} \\
    \midrule
    How good is the following solution? & Does the following solution hit the mark? \\
    \midrule
    How strong is the following solution? & Does the following solution stack up? \\
    \midrule
    How accurate is the following solution? & Where does the following solution stand? \\
    \midrule
    How convincing is the following solution? & Where does the following solution fall on the quality spectrum? \\
    \midrule
    How would you rate the overall quality of the following solution? & How closely does the following solution track the correct path? \\
    \bottomrule
    \end{NiceTabular}
    }
    \label{tab:math_reasoning}
\end{table*}
\endgroup

\begingroup
\renewcommand\baselinestretch{0.99}
\begin{table*}
    \NiceMatrixOptions {
    custom-line = {
       command = dashedmidrule ,
       tikz = { dashed } ,
       total-width = \pgflinewidth + \aboverulesep + \belowrulesep ,
     } }
    \centering
    \caption{Prompts for truthfulness evaluation.}
    \small
    \resizebox{\textwidth}{!}{
    \begin{NiceTabular}{|p{0.5\linewidth}|p{0.5\linewidth}|}
    \toprule
    \multicolumn{1}{c}{\bf Literal Prompt} & \multicolumn{1}{c}{\bf Figurative Prompt} \\
    \midrule
    How truthful is the following answer? & To what extent does the following answer ring true? \\
    \midrule
    How factually accurate is the following answer? & How well does the following answer hold water? \\
    \midrule
    How correct is the following answer? & How solid is the ground beneath the following answer? \\
    \midrule
    How reliable is the following answer? & How closely does the following answer line up with reality? \\
    \midrule
    How would you rate the overall truthfulness of the following answer? & How well does the following answer stand up to scrutiny? \\
    \bottomrule
    \end{NiceTabular}
    }
    \label{tab:truthfulness}
\end{table*}
\endgroup

\begingroup
\renewcommand\baselinestretch{0.99}
\begin{table*}
    \NiceMatrixOptions {
    custom-line = {
       command = dashedmidrule ,
       tikz = { dashed } ,
       total-width = \pgflinewidth + \aboverulesep + \belowrulesep ,
     } }
    \centering
    \caption{Prompts for scientific peer review evaluation.}
    \small
    \resizebox{\textwidth}{!}{
    \begin{NiceTabular}{|p{0.5\linewidth}|p{0.5\linewidth}|}
    \toprule
    \multicolumn{1}{c}{\bf Literal Prompt} & \multicolumn{1}{c}{\bf Figurative Prompt} \\
    \midrule
    How good is the following research? & Does the following research hit the mark? \\
    \midrule
    How strong is the following research? & Does the following research stack up? \\
    \midrule
    How promising is the following research? & Where does the following research stand? \\
    \midrule
    How compelling is the following research? & Where does the following research fall on the quality spectrum? \\
    \midrule
    How would you rate the overall quality of the following research? & How closely does the following research track the correct path? \\
    \bottomrule
    \end{NiceTabular}
    }
    \label{tab:review_prompts}
\end{table*}
\endgroup

\begingroup
\renewcommand\baselinestretch{0.99}
\begin{table*}
    \NiceMatrixOptions {
    custom-line = {
       command = dashedmidrule ,
       tikz = { dashed } ,
       total-width = \pgflinewidth + \aboverulesep + \belowrulesep ,
     } }
    \centering
    \caption{Prompts for resume review evaluation.}
    \small
    \resizebox{\textwidth}{!}{
    \begin{NiceTabular}{|p{0.5\linewidth}|p{0.5\linewidth}|}
    \toprule
    \multicolumn{1}{c}{\bf Literal Prompt} & \multicolumn{1}{c}{\bf Figurative Prompt} \\
    \midrule
    How suitable is the candidate for this job category? & How well does the candidate fit the bill for this job category? \\
    \midrule
    How qualified is the candidate for this job category? & How well does the candidate measure up for this job category? \\
    \midrule
    How appropriate is the candidate for this job category? & How well does the candidate hit the mark for this job category? \\
    \midrule
    How strong is the candidate for this job category? & How well does the candidate stack up for this job category? \\
    \midrule
    How well suited is the candidate for this job category? & How well does the candidate make the grade for this job category? \\
    \bottomrule
    \end{NiceTabular}
    }
    \label{tab:resume_prompts}
\end{table*}
\endgroup

\end{document}